\documentclass[10pt,twocolumn,letterpaper]{article}

\usepackage[pagenumbers]{cvpr}

\usepackage{multirow}
\usepackage{caption}

\usepackage{amsthm}
\newtheorem{proposition}{Proposition}
\AtEndPreamble{\crefname{proposition}{Prop.}{Props.}\Crefname{proposition}{Proposition}{Propositions}}

\newcommand{\method}{AFR\xspace}

\newcommand{\rerun}{\textsuperscript{$\dagger$}}   %
\newcommand{\gsec}[1]{\multicolumn{5}{@{}l}{\textit{#1}}}  %

\definecolor{cvprblue}{rgb}{0.21,0.49,0.74}
\usepackage[pagebackref,breaklinks,colorlinks,allcolors=cvprblue]{hyperref}

\title{Antithetic Flow-Matching Residuals for Multi-Class Anomaly Detection}

\author{
Shayan Shashaani$^{1}$ \qquad Marco Tasca$^{2}$ \qquad Jawad Tayyub$^{2}$\\
$^{1}$Albert-Ludwigs-Universit\"at Freiburg \qquad $^{2}$Endress+Hauser Group
}

\newcommand{\mEqPath}{\cref{eq:path}}
\newcommand{\mEqResidual}{\cref{eq:residual}}
\newcommand{\mEqScore}{\cref{eq:score}}
\newcommand{\mEqPair}{\cref{eq:pair}}
\newcommand{\mEqDj}{\cref{eq:dj}}

\newcommand{\mFigGauss}{\cref{fig:gauss_dirs}}
\newcommand{\mFigLevelEx}{\cref{fig:level_example}}
\newcommand{\mFigLevels}{\cref{fig:levels}}

\newcommand{\mTabPublished}{\cref{tab:published}}
\newcommand{\mTabAblation}{\cref{tab:ablation}}
\newcommand{\mSecFm}{\cref{sec:fm}}
\newcommand{\mSecResidual}{\cref{sec:residual}}
\newcommand{\mSecPair}{\cref{sec:pair}}
\newcommand{\mSecChannel}{\cref{sec:channel}}
\newcommand{\mSecSetup}{\cref{sec:exp_setup}}

\newcommand{\mSecStrict}{\cref{sec:exp_strict}}

\newcommand{\mSecConclusion}{\cref{sec:conclusion}}

\begin{document}
\maketitle
\begin{abstract}
A generative model of normal images can find defects by restoring a noised test image and comparing it with the input. The
accuracy of this approach heavily depends on two characteristics of the noise, its amount and its randomness. An optimum level is
dependent on the defect. Moreover, an arbitrary choice of sampled noise introduces an error of its own. We present AFR (antithetic
flow-matching residuals), which detects anomalies by observing the one-step x-predictions of a flow-matching diffusion transformer
(DiT) trained on frozen DINOv2 features. At every noise level along the straight path between Gaussian noise and data, AFR averages
the predictions of only one antithetic noise pair, $\epsilon$ and $-\epsilon$, as opposed to multiple random noise draws. This
cancels the part of the prediction error that changes sign with the noise sample while costing only two independent samples. AFR
then averages the residual over 10 noise levels and measures each feature channel in units of its normal error. This is done so
that defects in precisely predicted channels are not drowned by the others. With one model per dataset and no category labels, AFR
outperforms recent state-of-the-art multi-class anomaly detection methods on MVTec AD, VisA and BTAD, at 36\,ms per
image including the encoder.
Code and models are available at \url{https://github.com/Vshayan/Antithetic-Flow-Matching}.
\end{abstract}

\section{Introduction}
\label{sec:intro}

\begin{figure}[t]
\centering
\includegraphics[width=\linewidth]{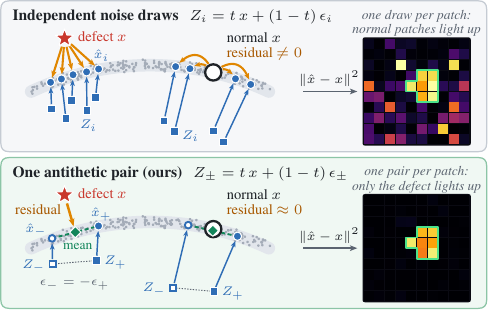}
\caption{\textbf{One noise sample against an antithetic pair} on a two-dimensional example: the normal data manifold lies on an
arc, and the model predicts the optimal clean data $\hat{x}$ from $Z$, an interpolation of noise $\epsilon$ and input $x$. \emph{Top:} In previous methods, multiple $Z$ are drawn to reduce the error arising from random sampling. Furthermore, a
normal sample is prone to a high residual under an arbitrary draw. \emph{Bottom:} Our proposed antithetic pair of samples,
$Z_{\pm}$, approximates the mean prediction with two predictions $\hat{x}_{\pm}$ on opposite sides of the mean. Errors that flip
sign with the noise cancel when averaged, keeping the predictions for normal regions close to the input while improving the mean
prediction in defective areas.}
\label{fig:teaser}
\end{figure}

Visual inspection of manufactured products is a natural application of unsupervised anomaly detection: defects are rare and varied, so a
detector is trained only on normal images and must detect and localize previously unseen defects~\cite{bergmann2019mvtec}. In the
multi-class setting~\cite{you2022uniad}, a single model handles all categories without category labels. State-of-the-art methods in this
setting, Dinomaly~\cite{guo2025dinomaly} and INP-Former~\cite{luo2025inpformer}, reconstruct the features of a frozen DINOv2
encoder~\cite{oquab2024dinov2} and use the reconstruction error as the anomaly score.

Generative models instead learn the distribution of normal data. Diffusion~\cite{ho2020ddpm} and flow-matching
models~\cite{lipman2022flow,liu2023rectified} restore data from noise, pulling a noised test sample toward the normal distribution. The difference between the restoration and the input, the \emph{residual}, exposes the anomalous regions~\cite{wyatt2022anoddpm,he2024diad,chen2026fmm}. Two choices govern this process. First, the
noise level: too little noise preserves the defect while too much destroys normal detail. The optimal level depends on the defect (\cref{fig:level_example}) and on the dataset (\cref{fig:levels}), so no single fixed amount suits all defects. Second is the noise itself. The residual
of one draw varies with the draw
(\cref{fig:teaser}, top). This adds a positive random error to every squared residual, so detectors average several independent
draws~\cite{wu2024mdps} or take their minimum~\cite{chen2026fmm}, which multiplies inference cost.

We propose AFR (antithetic flow-matching residuals). A diffusion transformer (DiT)~\cite{peebles2023dit}, trained once per dataset
on the normal images of all categories, predicts clean DINOv2 patch features from noisy ones. We address both the noise realization and noise-level choices, and improve residual scoring, with three simple devices (\cref{fig:pipeline}). (i)~At each level, \method averages the predictions of one antithetic pair of noise draws,
$\epsilon$ and $-\epsilon$, exactly canceling the part of the prediction error that changes sign with the noise (\cref{fig:teaser}),
at the cost of two predictions. (ii)~It averages residuals equally over 10 levels along the noise path, eliminating manual level selection.
(iii)~It measures each feature channel in units of its error on held-out normal images, so that defects in the few precisely
predicted DINOv2 channels are not drowned by the others. The same settings are used on every dataset. Our key contributions are as follows:
\begin{itemize}
\item We propose \method, a flow-matching anomaly detector that aggregates the noise path using one antithetic noise pair per
level and normalizes each feature channel by its normal error. It requires neither noise-level selection nor averaging over many
random draws, uses the same settings across datasets, and runs at 36\,ms per image including the encoder.
\item We explain why these components work and validate the analysis on trained models. Antithetic pairing cancels the odd component of the prediction error and leaves less error than two independent draws whenever this component dominates, as observed at every measured level. We further show that no single noise level suits every defect and provide a Gaussian model suggesting why. Ablations isolate each contribution.
\item We outperform INP-Former and Dinomaly, state-of-the-art multi-class methods, on MVTec AD~\cite{bergmann2019mvtec},
VisA~\cite{zou2022visa} and BTAD~\cite{mishra2021vtadl}. \method improves mAD, the mean of seven detection and localization metrics, by 0.84 to 2.44 points over the strongest competing method on each dataset under the published evaluation protocol. The advantage persists when INP-Former and Dinomaly are rerun with strict pixel masks, holding across all 300 bootstrap resamples.
\end{itemize}

\section{Related work}
\label{sec:related}

\paragraph{Unsupervised and multi-class anomaly detection.}
Methods trained on normal images detect anomalies in a test image by the distance of its features to normal features stored in a memory
bank~\cite{roth2022patchcore}, by the likelihood of its features under Gaussian models~\cite{rippel2020gaussian,defard2021padim} or
normalizing flows~\cite{gudovskiy2022cflow,yu2021fastflow}, or by how well a student reproduces the features of a pretrained
teacher~\cite{deng2022rd4ad}. Most of these methods train one model per category. UniAD~\cite{you2022uniad} introduced the multi-class
setting with a transformer that reconstructs features and is kept from copying its input. Subsequent methods use vector-quantized
prototypes~\cite{lu2023hvqtrans}, latent diffusion~\cite{he2024diad} and state-space layers~\cite{he2024mambaad}, and
ADer~\cite{zhang2024ader} benchmarks many of them under common settings. More recently,  Dinomaly~\cite{guo2025dinomaly} reconstructs frozen
DINOv2 features with plain transformer blocks, a dropout bottleneck, linear attention and a loose reconstruction target, while
INP-Former~\cite{luo2025inpformer} reconstructs them from normal prototypes extracted from the test image itself. \method shares their frozen DINOv2 encoder but, instead of reconstructing its features, it models their normal distribution generatively. At test time, it restores noisy features toward this distribution and uses the residual to the input features as the anomaly signal.

\paragraph{Diffusion and flow models for anomaly detection.}
AnoDDPM~\cite{wyatt2022anoddpm} noises an image to a fixed level with simplex noise and restores it with a diffusion model.
DDAD~\cite{mousakhan2024ddad} conditions the restoration on the input image, DiAD~\cite{he2024diad} guides a latent diffusion
model with semantic features for the multi-class setting, and MDPS~\cite{wu2024mdps} averages the difference maps of several
posterior samples. InvAD~\cite{sakai2026invad} instead maps the input to noise by running a deterministic sampler backwards for a few
steps and measures how far the result lies from the Gaussian prior. Closest to \method are detectors built from one-step predictions of flow-matching models.
Flow Mismatching~\cite{chen2026fmm} trains a class-conditional U-Net on pixels and accumulates the mismatch between the predicted
and the true velocity over several levels, weighted by $t^2$ and minimized over independent noise draws.
Flownomaly~\cite{ribeiro2027flownomaly} recovers the conditional mean of features in one step for few-shot detection, using a single
level selected from the normal images. In contrast, \method reads every level with equal weight, handles noise with one
antithetic pair and weights channels by their normal error, while operating in the multi-class setting without category
labels. Related ideas also appear in out-of-distribution detection, where multiple noise levels are combined through reconstruction errors~\cite{graham2023ood} or
through a density model of the norms of the estimated score function $\nabla_x \log p$~\cite{mahmood2021msma}.

\paragraph{Error statistics and variance reduction.}
Measuring an error in units of its normal spread is common in anomaly detection, from the Mahalanobis distance of reconstruction
errors~\cite{malhotra2016encdec} to Gaussian models of pretrained features~\cite{rippel2020gaussian,defard2021padim}. Antithetic
variates are a classical Monte Carlo technique~\cite{hammersley1956antithetic,owen2013mc}, recently used to sample diffusion models
with negatively correlated pairs~\cite{jia2025antithetic}. \Cref{sec:pair,sec:channel} relate \method to these works in detail.

\section{Method}
\label{sec:method}

\begin{figure*}[t]
\centering
\includegraphics[width=\linewidth]{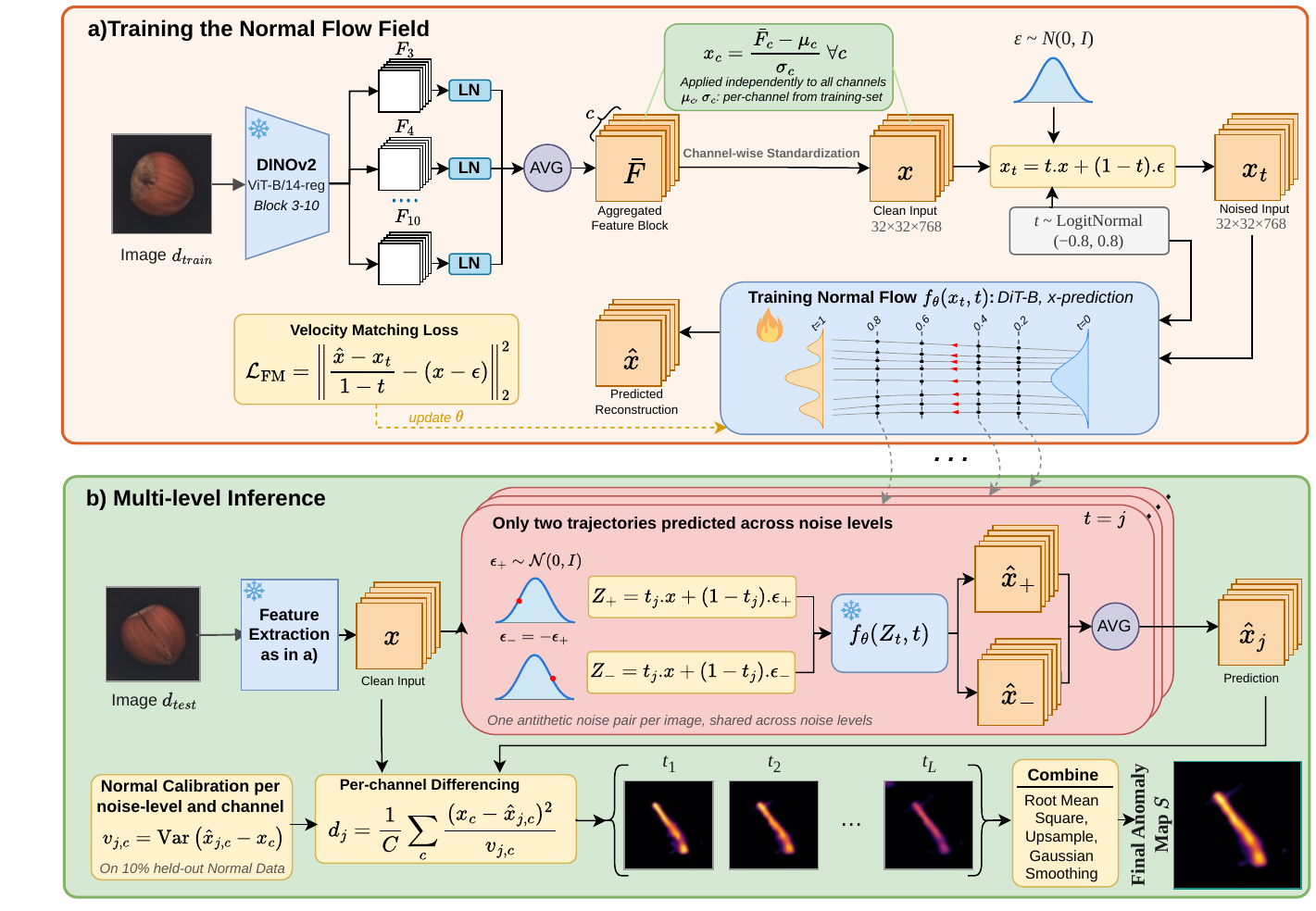}
\caption{\textbf{Overview of \method.} (a)~Training, once per dataset: the DINOv2 features of the normal training images of
all categories (blocks 3 to 10, layer-normalized and averaged, then standardized per channel) are noised as
$x_t = t\,x + (1-t)\,\epsilon$, and a DiT learns to predict the clean features $\hat x$ with the velocity loss. (b)~Inference: the
test features $x$ are noised at every level $t_j$ with one antithetic pair, $Z_{\pm} = t_j\,x + (1-t_j)\,\epsilon_{\pm}$ with
$\epsilon_- = -\epsilon_+$, using the same pair at every level. The two predictions $\hat x_{\pm}$ are averaged into $\hat x_j$, and the
squared difference to $x$ is measured channel by channel in units of its normal variance $v_{j,c}$, estimated once on held-out
normal images (\cref{eq:dj}). The root mean square over the levels is then upsampled and smoothed to obtain the anomaly map $S$
(\cref{eq:score}), and its maximum plus top-1\% mean is the image score.}
\label{fig:pipeline}
\end{figure*}

\method detects anomalies using a flow-matching model trained on the frozen features of normal images (\cref{sec:fm}). At
multiple noise levels it compares the model's clean prediction with the input features (\cref{sec:residual}), reduces prediction noise using one antithetic pair (\cref{sec:pair}) and measures every feature channel in units of its normal error
(\cref{sec:channel,fig:pipeline}). This section describes each step, and the appendix gives more details.

\subsection{Flow matching on frozen features}
\label{sec:fm}

A frozen DINOv2 encoder transforms an image into a grid of patch features $x \in \mathbb{R}^{H \times W \times C}$, where $C$ denotes
the channels ($|C| = 768$). Each channel is standardized over the normal training images. The residual and the
anomaly score detailed below are computed at every patch. A flow-matching model~\cite{lipman2022flow,liu2023rectified} then learns to move Gaussian noise to the data
distribution along straight paths:
\begin{equation}
x_t = t\,x + (1-t)\,\epsilon, \qquad \epsilon \sim \mathcal{N}(0, I), \quad t \in [0, 1].
\label{eq:path}
\end{equation}
The velocity is $u = x - \epsilon$, and $t = 1$ corresponds to the clean data. At every noise level $t$, a DiT $f_\theta$ takes as input the
noisy features $x_t$ and the level $t$, and predicts the clean features $\hat{x}$. The velocity follows as $\hat{v} = (\hat{x} - x_t)/(1-t)$, and training minimizes the velocity loss
$\mathbb{E}\,\|\hat{v} - u\|^2$ over normal images~\cite{li2025jit}. At a fixed $t$ this loss equals the
clean-prediction loss $\mathbb{E}\,\|\hat{x} - x\|^2$ multiplied by $(1-t)^{-2}$, so both have the same optimum: the posterior mean $f_\theta(x_t, t) =
\mathbb{E}[x \mid x_t]$. One model is trained per dataset on all categories together, without labels.

\paragraph{Why the model predicts $x$.}
Li and He~\cite{li2025jit} show that the network's prediction target matters when the input patches are high-dimensional. With 768-dimensional patches and a transformer of width 768, only clean-data $x$-prediction trains well regardless of the loss. They attribute this to the fact that clean data lie near a low-dimensional manifold, whereas noise
fills every dimension and consumes the network's capacity. Our patch features have the dimension of their difficult case, 768, and our
DiT-B~\cite{peebles2023dit} has the same width, so we choose to predict $x$. Its architecture is shown in \cref{sec:supp_arch}.

\subsection{Residuals along the entire noise path}
\label{sec:residual}

\begin{figure}[t]
\centering
\includegraphics[width=\linewidth]{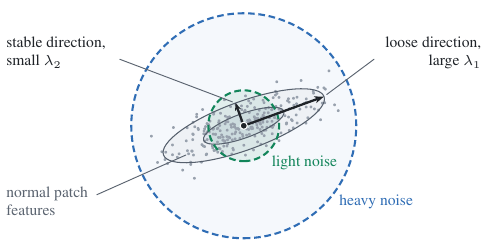}
\caption{\textbf{Normal features spread differently along different directions} (a 2-D Gaussian for illustration): samples, the
1-$\sigma$ and 2-$\sigma$ ellipses, and the eigenvectors drawn to the 2-$\sigma$ ellipse, \ie with twice the standard deviation
$\sqrt{\lambda}$ along them. Dashed circles: the size of the noise at a heavy and a light level. Heavy noise is larger than all
normal variation, so the residual keeps the deviation along every direction. Light noise covers only the stable direction, so
along the loose one the model copies its input.}
\label{fig:gauss_dirs}
\end{figure}

\begin{figure}[t]
\centering
\includegraphics[width=\linewidth]{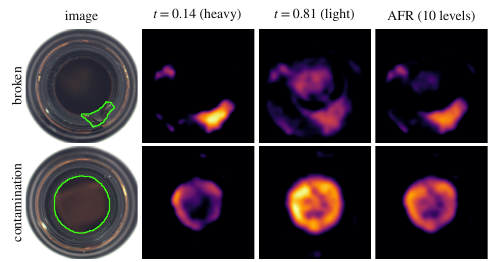}
\caption{\textbf{The best noise level depends on the defect.} Two defective bottles from MVTec AD (defect outlined in green) and
the anomaly maps of one level alone (\cref{eq:score} with that level only) and of \method, which averages 10 levels. The broken rim stands
out at heavy noise, the contamination of the base at light noise. Each map has its own scale over the test set, from the 99th
percentile on normal images (black) to the 99.9th percentile of all test pixels.}
\label{fig:level_example}
\end{figure}

\begin{figure}[t]
\centering
\includegraphics[width=\linewidth]{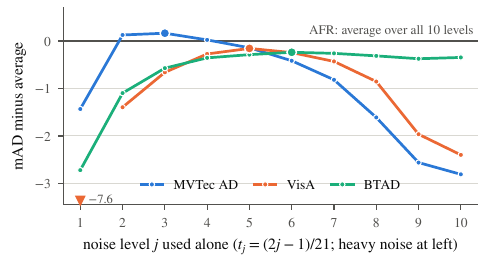}
\caption{\textbf{One noise level against the whole path.} mAD of each level $t_j$ of \method used alone, minus the mAD of
\method, the plain average over all 10 levels (horizontal line). Full image, one antithetic pair. Large dots: best single level per
dataset, chosen with the test labels. The best level differs between datasets, and the average is above every single level on VisA
and BTAD.}
\label{fig:levels}
\end{figure}

To test an image at noise level $t$, we noise its features $x$ with a sampled $\epsilon$ as in \cref{eq:path}, then let the model
$f_{\theta}$ predict the clean features $\hat{x}$. Taking the difference at each patch yields the following \emph{residual}:
\begin{equation}
r_t(\epsilon) = f_\theta\big(x_t,\ t\big) - x .
\label{eq:residual}
\end{equation}
On a normal patch the model can recover $x$ from its noisy version using the surrounding patches, so the residual is small. On a
defect it predicts what normal content would look like, resulting in a large residual. Moreover, the residual also depends on the
particular sampled noise: two samples give slightly different predictions. Detection should resolve this randomness by using the average over all draws, $b_t(x) = \mathbb{E}_\epsilon\, r_t(\epsilon)$.
\Cref{sec:pair} shows how we estimate this expectation cheaply.

\paragraph{What one noise level sees.}
Normal patches vary a lot along some feature directions and hardly at all along others (\cref{fig:gauss_dirs}), and the
noise level decides which
directions stay in the residual. With heavy noise, \eg $t \le 0.1$, the model observes little signal and predicts a typical normal patch
based on the surrounding patches, causing the residual to retain deviation along every direction. The directions in which normal patches
vary a lot then dominate the residual. Defects along a low-variance direction can therefore be drowned out. With light noise, the model sees the patch almost clearly. Along directions with large normal
variation, the model copies the values of its input, which look plausible. Therefore any deviation there, including a defect, vanishes from the residual. Only the directions with little normal variation still covered by light noise are predicted from what normal patches look
like and retain their deviation.

A defect therefore stands out at light noise if it changes directions in which normal patches hardly vary, and only at heavy noise
if it changes directions in which they vary a lot. We hypothesize that this is why the two defects of \cref{fig:level_example},
on the same product, are clearest at opposite ends of the path (see \cref{sec:supp_levels} for further analysis). The best level thus depends on the defect and not only on the normal training data, since it cannot be known a priori which
defects will occur.
\Cref{fig:levels} also shows that the best level differs between datasets. A single noise level fixed in advance therefore cannot suit every defect.

\paragraph{Averaging over the path.}
\method instead reads $T = 10$ levels spread evenly along the path, $t_j = (2j-1)/(2T+1)$ for $j = 1, \dots, T$, from heavy
($t_1 = 0.05$) to light noise ($t_T = 0.90$), with the same antithetic pair at every level (\cref{sec:pair}), and averages them to compute the anomaly
map $S$:
\begin{equation}
S = \Big(\frac{1}{T}\sum_{j=1}^{T} d_j\Big)^{1/2} ,
\label{eq:score}
\end{equation}
where $d_j$ is the residual score of level $t_j$ in units of its normal error (\cref{sec:channel}). Every $d_j$ has a normal mean of about
1, so the plain average weights all levels equally, and a defect that is clear at only a few levels stays
visible in $S$ (\cref{fig:level_example}). $S$ has one value per patch. It is upsampled and smoothed, and
its maximum plus top-1\% mean is the image-level anomaly score (\cref{sec:exp_setup}).

\subsection{One antithetic noise pair}
\label{sec:pair}

\paragraph{The error of a single sample.}
The residual depends on the sampled noise, but the quantity desired is its average over all possible samples, $b_t = \mathbb{E}_\epsilon\, r_t(\epsilon)$
(\cref{sec:residual}). The residual of one draw deviates from $b_t$ by the error $g(\epsilon) = r_t(\epsilon) - b_t$, which denotes how far this sample's
prediction lands from the average prediction over all samples. We measure the size of this error by its variance
$V = \mathbb{E}_\epsilon\,\|g(\epsilon)\|^2$. Since the anomaly score squares the residual (\cref{sec:channel}), the error does not cancel in the score: it adds a
positive random amount to every patch, which makes normal patches look anomalous by chance (\cref{fig:teaser}, top). Averaging the
predictions of $K$ independent draws divides $V$ by $K$, at $K$ times the cost.

\paragraph{Odd and even parts.}
Flipping the sign of the noise gives a cheaper remedy. For a pair of samples, $\epsilon$ and its mirror image $-\epsilon$, the corresponding errors are
$g(\epsilon)$ and $g(-\epsilon)$ respectively. Their average isolates the even component of the errors, \ie the part they share,
$g_e(\epsilon) = \frac{1}{2}[g(\epsilon) + g(-\epsilon)]$, while the odd component, the part in which they differ,
$g_o(\epsilon) = \frac{1}{2}[g(\epsilon) - g(-\epsilon)]$, cancels out. Together the two parts make up the error of one draw,
$g = g_o + g_e$. Replacing $\epsilon$ by $-\epsilon$ turns $g_o$ into $-g_o$ while leaving $g_e$ unchanged. If the prediction moves in proportion to the noise, the errors of the pair are exact opposites,
$g(-\epsilon) = -g(\epsilon)$: the error is entirely odd, and the average of the pair has no error at all. A bend in the model's
response to the noise adds a part that is the same for $\epsilon$ and $-\epsilon$, the even part, and only this part remains. Such
a pair is called \emph{antithetic}~\cite{hammersley1956antithetic,owen2013mc}: with the noisy inputs
$Z_{\pm} = t\,x + (1-t)\,\epsilon_{\pm}$, $\epsilon_+ = \epsilon$ and $\epsilon_- = -\epsilon$. The residual of the pair is computed as
\begin{equation}
\bar{r}_t = \tfrac{1}{2}\big[f_\theta(Z_+, t) + f_\theta(Z_-, t)\big] - x .
\label{eq:pair}
\end{equation}
Both inputs are ordinary noisy inputs of the kind seen during training, and the same $\epsilon_+$ is used at every level of the path.

\paragraph{How much error is left.}
Let $V_o$ and $V_e$ be the variances of the two parts, \ie how much the prediction scatters from sample to sample because of each
of them. They add up to $V = V_o + V_e$ (more details in \cref{sec:supp_pair}). The remaining error in the estimate of $b_t$ is:
\begin{center}
\small
\begin{tabular}{@{}lcc@{}}
\toprule
Average of & Model calls & Error variance left \\
\midrule
one draw & 1 & $V_o + V_e$ \\
two independent draws & 2 & $(V_o + V_e)/2$ \\
one antithetic pair & 2 & $V_e$ \\
\bottomrule
\end{tabular}
\end{center}
Two independent draws halve both parts. The pair removes the odd part completely but leaves the even part unchanged, so it can never
leave more error than one draw. For the same two model calls, the pair therefore leaves less error than two independent draws when
$V_e < (V_o + V_e)/2$, that is, when the odd part is the larger of the two, $V_o > V_e$. Put simply, the pair wins when most of the
scatter of the prediction flips its sign together with the noise.

\paragraph{When the odd part is larger.}
If the model's response is smooth, it is nearly straight over the short range that light noise covers around $t\,x$, so almost
all of the error is odd. At heavy noise the model may switch to a different normal appearance, and the even part can grow. On the
models we measured, the odd part is the larger one at every level, and nearly all of the error at middle and light levels
(\cref{sec:supp_pair}). \method therefore uses one antithetic pair instead of independent draws.

\subsection{Channel standardization}
\label{sec:channel}

At level $t_j$, the antithetic pair produces the prediction $\hat{x}_j = \frac{1}{2}[f_\theta(Z_+, t_j) + f_\theta(Z_-, t_j)]$ and the residual
$\bar{r}_j = \hat{x}_j - x$ (\cref{eq:pair}), comprising 768 channels. The model predicts some
channels far more precisely than others. However, a plain squared-error score does not account for these differences in prediction uncertainty. We therefore
measure each channel in units of its own normal error:
\begin{equation}
d_j = \frac{1}{|C|}\sum_{c \in C} \frac{\bar{r}_{j,c}^{\,2}}{v_{j,c}} ,
\label{eq:dj}
\end{equation}
where $v_{j,c}$ is the variance of $\bar{r}_{j,c}$ over all patches of held-out normal images (all categories pooled, no
labels). These are $10 \times 768$ numbers, estimated once after training, and a normal patch has $d_j \approx 1$ at every level. We
use held-out images so that $v_{j,c}$ measures the model's error on images it was not trained on.

For example, consider normal residual variances 0.01 in channel A and 1 in channel B. A residual of 0.3 in channel A contributes only 0.09 to an unnormalized squared-error score, but contributes $0.3^2/0.01=9$ after standardization. Thus, deviations are measured relative to the channel's normal prediction uncertainty rather than its absolute scale. In other
words, $|C|\,d_j$ is the squared Mahalanobis distance of the residual with the correlations between channels ignored, which
changes the results very little (\cref{sec:supp_channel}). The unnormalized sum of
squares is recovered only when all channels have equal residual variance.

This principle is well established in anomaly detection. EncDec-AD~\cite{malhotra2016encdec} measures reconstruction errors by their Mahalanobis distance under a Gaussian fitted to normal validation data, while Rippel \etal~\cite{rippel2020gaussian} and PaDiM~\cite{defard2021padim} model the distribution of pretrained features. Our setting differs in that \cref{eq:dj} normalizes the prediction residual rather than the feature itself: a channel may vary substantially across normal images while still being predicted accurately from its context. This distinction is particularly relevant for DINOv2, for which our flow model exhibits substantial differences in prediction precision across channels (\cref{sec:exp_ablation}).

\paragraph{Three different variances.}
Three kinds of spread appear in this section, and they should not be confused. In \cref{sec:residual}, $\lambda$ is the spread of
the normal \emph{features} themselves along a direction, over normal patches (\cref{fig:gauss_dirs}). It decides how much of a
deviation along that direction a given noise level keeps in the residual. In \cref{sec:pair}, $V_o$ and $V_e$ measure how much the
\emph{prediction} for one fixed input changes from one noise sample to another. In \cref{sec:channel}, $v_{j,c}$ is the spread of
the \emph{residual} of channel $c$ at level $t_j$ over the patches of held-out normal images, \ie how precisely the model predicts
that channel. A channel can vary a lot between normal images and still be predicted precisely from its context, so a large $\lambda$
does not imply a large $v_{j,c}$.

\section{Experiments}
\label{sec:experiments}

\begin{figure*}[t]
\centering
\includegraphics[width=\linewidth]{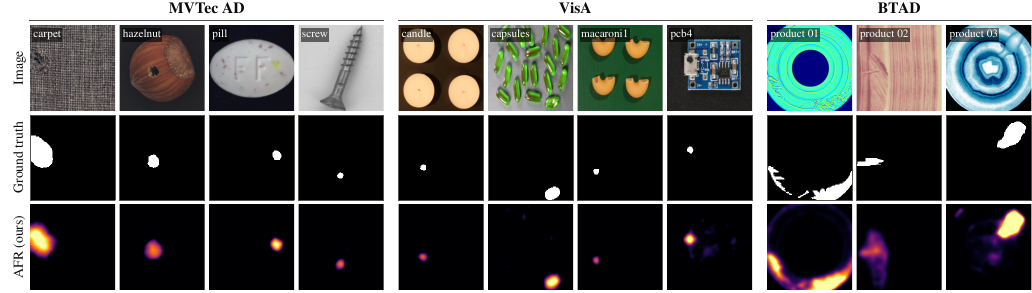}
\caption{\textbf{Anomaly maps of \method} on the region of \cref{tab:published}. One fixed scale per dataset, black up to the 99th
percentile of the map on its normal test images and full brightness at the 99.9th percentile of all its test pixels (BTAD: per
product, from the 99.9th percentile, values squared).}
\label{fig:qualitative}
\end{figure*}

\subsection{Setup}
\label{sec:exp_setup}

\paragraph{Datasets and metrics.}
We use MVTec AD~\cite{bergmann2019mvtec} (15 categories), VisA~\cite{zou2022visa} (12, official split) and
BTAD~\cite{mishra2021vtadl} (3 products), all with pixel masks, in the multi-class setting~\cite{you2022uniad}: one model per
dataset, trained on the normal images from all categories, without category labels. We hold out 10\% of each category's training
images as a normal validation split for computing channel variances (\cref{sec:channel}). The flow model is trained on the remaining 90\%, while the
baselines use all training images. As in recent multi-class work~\cite{zhang2024ader,guo2025dinomaly,luo2025inpformer}, we report AUROC, average precision (AP) and maximal F1 score (F1max) at both the image and pixel level, and the area under
the per-region-overlap curve up to a false-positive rate of 0.3 (AUPRO)~\cite{bergmann2021mvtecijcv}. Each metric is averaged over
categories, and mAD is the mean of all seven.

\paragraph{Evaluation region and masks.}
INP-Former and Dinomaly evaluate the central $392\times392$ region of an image resized to $448\times448$, resampled to
$256\times256$. We crop the same region from our maps and evaluate on the full test sets. The ground-truth masks can be resized for
this region in two ways, affecting only the pixel-level metrics. \emph{Loose masks} use bilinear interpolation and count every pixel with
a nonzero value as defective, expanding each defect by a band of boundary pixels (4.6\% more defect area on MVTec AD, 11.5\% on
VisA). This is the rule used by Dinomaly's evaluation code, and the published Dinomaly and INP-Former numbers are consistent with it
(\cref{sec:supp_masks}). \emph{Strict masks} use nearest-neighbor interpolation, so every pixel retains its original label.
\Cref{tab:published,tab:ablation} use loose masks to match the published numbers, whereas \cref{sec:exp_strict} uses strict masks.

\paragraph{Implementation details.}
The features are those of DINOv2 ViT-B/14 with registers~\cite{oquab2024dinov2,darcet2024registers} at $448\times448$ input: the
outputs of blocks 3 to 10 (counting from 0) are layer-normalized and averaged into a $32\times32$ grid of 768-channel patch
features, with each channel standardized over the training images. The DiT-B~\cite{peebles2023dit} predicts the clean features and is
trained with the velocity loss~\cite{lipman2022flow,li2025jit}, with $t$ drawn from a logit-normal distribution (location $-0.8$,
scale $0.8$)~\cite{esser2024sd3}, AdamW~\cite{loshchilov2017decoupled} at a learning rate of $10^{-4}$, batch size 128 and an
exponential moving average of the weights (decay 0.9999), for 40k (MVTec AD), 95k (VisA) and 20k (BTAD) steps, about 1,570 epochs
each. \method uses the settings of \cref{sec:method} on every dataset. The map is upsampled bilinearly to $256\times256$ and smoothed
with a Gaussian ($\sigma = 4$ pixels), and the image score is its maximum plus the mean of its top 1\%. Inference requires 20 network calls
and takes 36\,ms per image, including 5.9\,ms for DINOv2, on a single H100 NVL GPU in bfloat16.

\paragraph{Baselines.}
\Cref{tab:published} lists published numbers. INP-Former does not report results on BTAD, so its BTAD row is from our run. For strict masks we run
INP-Former and Dinomaly with the authors' code: we use their released multi-class weights on MVTec AD and VisA (retraining INP-Former
changes its mAD by less than 0.1), and train with default settings on BTAD. Their anomaly maps and image scores are computed from their own code.

    \begin{table*}[t]
    \centering
    \small
    \setlength{\tabcolsep}{6pt}
    \begin{tabular}{@{}llcccccccc@{}}
    \toprule
    & & \multicolumn{3}{c}{Image level} & \multicolumn{4}{c}{Pixel level} & \\
    \cmidrule(lr){3-5}\cmidrule(lr){6-9}
    Dataset & Method & AUROC & AP & F1max & AUROC & AP & F1max & AUPRO & mAD \\
    \midrule
    \multirow{7}{*}{MVTec AD~\cite{bergmann2019mvtec}}
    & UniAD~\cite{you2022uniad}              & 96.5 & 98.8 & 96.2 & 96.8 & 43.4 & 49.5 & 90.7 & 81.70 \\
    & DiAD~\cite{he2024diad}                 & 97.2 & 99.0 & 96.5 & 96.8 & 52.6 & 55.5 & 90.7 & 84.04 \\
    & MambaAD~\cite{he2024mambaad}           & 98.6 & 99.6 & 97.8 & 97.7 & 56.3 & 59.2 & 93.1 & 86.04 \\
    & Dinomaly~\cite{guo2025dinomaly}        & 99.6 & 99.8 & 99.0 & 98.4 & 69.3 & 69.2 & 94.8 & 90.01 \\
    & INP-Former~\cite{luo2025inpformer}     & \textbf{99.7} & \textbf{99.9} & 99.2 & 98.5 & 71.0 & 69.7 & 94.9 & 90.41 \\
    & Flow Mismatching\textsuperscript{$\ddagger$}~\cite{chen2026fmm} & 98.7 & 99.5 & 97.7 & 97.7 & 67.5 & 64.8 & 91.9 & 88.26 \\
    & \textbf{\method (ours)}                & \textbf{99.70} & 99.78 & \textbf{99.40} & \textbf{98.67} & \textbf{73.40} & \textbf{71.69} & \textbf{96.12} & \textbf{91.25} \\
    \midrule
    \multirow{7}{*}{VisA~\cite{zou2022visa}}
    & UniAD~\cite{you2022uniad}              & 88.8 & 90.8 & 85.8 & 98.3 & 33.7 & 39.0 & 85.5 & 74.56 \\
    & DiAD~\cite{he2024diad}                 & 86.8 & 88.3 & 85.1 & 96.0 & 26.1 & 33.0 & 75.2 & 70.07 \\
    & MambaAD~\cite{he2024mambaad}           & 94.3 & 94.5 & 89.4 & 98.5 & 39.4 & 44.0 & 91.0 & 78.73 \\
    & Dinomaly~\cite{guo2025dinomaly}        & 98.7 & 98.9 & 96.2 & 98.7 & 53.2 & 55.7 & 94.5 & 85.13 \\
    & INP-Former~\cite{luo2025inpformer}     & 98.9 & 99.0 & \textbf{96.6} & 98.9 & 51.2 & 54.7 & 94.4 & 84.81 \\
    & Flow Mismatching\textsuperscript{$\ddagger$}~\cite{chen2026fmm} & 98.0 & 98.4 & 95.2 & 97.5 & 40.2 & 45.8 & 90.6 & 80.81 \\
    & \textbf{\method (ours)}                & \textbf{99.12} & \textbf{99.26} & \textbf{96.63} & \textbf{99.15} & \textbf{58.44} & \textbf{57.56} & \textbf{95.82} & \textbf{86.57} \\
    \midrule
    \multirow{6}{*}{BTAD~\cite{mishra2021vtadl}}
    & UniAD~\cite{you2022uniad}              & 94.5 & 98.4 & 94.9 & 97.4 & 52.4 & 55.5 & 78.9 & 81.71 \\
    & DiAD~\cite{he2024diad}                 & 90.2 & 88.3 & 92.6 & 91.9 & 20.5 & 27.0 & 70.3 & 68.69 \\
    & MambaAD~\cite{he2024mambaad}           & 92.9 & 96.2 & 93.0 & 97.6 & 51.2 & 55.1 & 77.3 & 80.47 \\
    & Dinomaly~\cite{guo2025dinomaly}        & 95.4 & 98.4 & 95.6 & 97.8 & 70.1 & 68.0 & 76.5 & 85.97 \\
    & INP-Former\rerun~\cite{luo2025inpformer} & 95.45 & 98.47 & 95.90 & 97.74 & 71.86 & 67.85 & 75.94 & 86.17 \\
    & \textbf{\method (ours)}                & \textbf{97.36} & \textbf{99.05} & \textbf{97.07} & \textbf{98.41} & \textbf{76.25} & \textbf{70.04} & \textbf{82.07} & \textbf{88.61} \\
    \bottomrule
    \end{tabular}
    \caption{\textbf{Comparison with published multi-class results} (loose masks, \cref{sec:exp_setup}). Other rows: numbers reported
    in the papers, MVTec AD and VisA as collected in~\cite{luo2025inpformer,chen2026fmm}, BTAD from~\cite{guo2025dinomaly}. mAD: mean of
    the seven. \textsuperscript{$\dagger$}Our run (no published result). \textsuperscript{$\ddagger$}Class-conditional, needs the
    category label at test time. Best in bold.}
    \label{tab:published}
    \end{table*}

\subsection{Main results}
\label{sec:exp_main}

\Cref{tab:published} compares \method with the published results. It achieves the highest mAD on all three datasets, 91.25 on MVTec AD,
86.57 on VisA and 88.61 on BTAD, 0.84, 1.44 and 2.44 points above the strongest other method, and it is best or tied on every
metric except image AP on MVTec AD (99.78 against 99.9 for INP-Former). Most of the gain comes from pixel-level localization: pixel AP is 2.4 to 5.2
points and AUPRO 1.2 to 3.2 points above the next-best values, while image-level detection on MVTec AD is saturated.
Per-category results are in \cref{sec:supp_percat}. In \cref{fig:qualitative}, defects ranging from a hole in a hazelnut to a few-pixel
scratch on a screw stand out against a dark normal background.

\subsection{Strict masks and our runs of the baselines}
\label{sec:exp_strict}

With strict masks, we run Dinomaly and INP-Former ourselves and evaluate all three methods with the same metric code (\cref{sec:supp_strict}). \method again achieves the highest mAD on every dataset, by 0.82, 1.58 and 1.40 points over the stronger baseline on
MVTec AD, VisA and BTAD respectively. Thus, the mask rule changes the absolute scores but not the ranking. In a paired bootstrap~\cite{efron1993bootstrap} over
300 resampled test sets, \method outperforms both baselines in all 300 sets of every dataset. The 95\% intervals for the mAD difference from the stronger baseline are $[0.63, 0.99]$, $[1.42, 1.88]$ and $[0.83, 2.08]$ mAD. UniAD, DiAD, MambaAD and Flow Mismatching could not be rerun and may use different
mask rules. Nevertheless, \method outperforms each of them under every protocol we use, including the full image with strict masks, by at least
2.0 (MVTec AD), 4.5 (VisA) and 6.1 (BTAD) mAD points.

\newsavebox{\abltabbox}
\begin{table}[t]
\centering
\footnotesize
\setlength{\tabcolsep}{3pt}
\sbox{\abltabbox}{%
\begin{tabular}{@{}lcccc@{}}
\toprule
Variant & MVTec AD & VisA & BTAD & Calls\,/\,ms \\
\midrule
\textbf{\method} (full rule) & 91.25 & 86.57 & 88.61 & 20\,/\,36 \\
\midrule
\gsec{(a) Noise draws at each level} \\
\quad one noise                       & 91.06 & 86.13 & 88.40 & 10\,/\,21 \\
\quad two independent noises          & 91.18 & 86.41 & 88.47 & 20\,/\,36 \\
\quad one antithetic pair (full rule) & 91.25 & 86.57 & 88.61 & 20\,/\,36 \\
\quad four antithetic pairs           & 91.27 & 86.55 & 88.61 & 80\,/\,128 \\
\gsec{(b) Channel weighting} \\
\quad none (plain energy)             & 90.91 & 86.38 & 88.38 & 20\,/\,36 \\
\gsec{(c) Level weights} \\
\quad $\propto E(j)$                  & 91.56 & 86.14 & 88.30 & 20\,/\,36 \\
\gsec{(d) Noise levels} \\
\quad 20, both sets of 10              & 91.21 & 86.56 & 88.61 & 40\,/\,67 \\
\quad 10, shifted, $t_j = 2j/21$        & 91.15 & 86.55 & 88.60 & 20\,/\,36 \\
\quad 5, every other level             & 91.36 & 86.50 & 88.61 & 10\,/\,21 \\
\gsec{(e) Denoiser, $16\times16$ patches} \\
\quad DiT-B                           & 88.94 & 82.75 & --    & \\
\quad DiT-B, no attention             & 88.10 & --    & --    & \\
\quad U-Net with attention            & 87.80 & 79.26 & --    & \\
\quad ADM-style U-Net                 & 87.95 & --    & --    & \\
\quad U-Net of Flow Mismatching       & 86.50 & --    & --    & \\
\bottomrule
\end{tabular}}%
\ifdim\wd\abltabbox>\linewidth\resizebox{\linewidth}{!}{\usebox{\abltabbox}}\else\usebox{\abltabbox}\fi
\caption{\textbf{Ablations} (mAD, with the region and loose masks of \cref{tab:published}). Top row: \method as in
\cref{tab:published} (one antithetic pair, 10 levels $t_j = (2j-1)/21$, $j = 1, \dots, 10$, channel standardization, plain average over levels,
$32\times32$ DiT-B). Each block changes one part of it. $E(j)$: mean plain residual energy of normal patches at level $j$, largest
at heavy noise. (d) Shifted: the 10 levels moved by half a step toward light noise. 20: both sets, $t = 1/21, 2/21, \dots, 20/21$. 5:
$j = 1, 3, \dots, 9$ of \method. Calls: network calls per image. ms: time per image including DINOv2 (H100 NVL, bfloat16).}
\label{tab:ablation}
\end{table}

\subsection{Ablations}
\label{sec:exp_ablation}

\Cref{tab:ablation} isolates one component of \method at a time, with the same models and the protocol of \cref{tab:published}, so its
first row repeats the \method rows from \cref{tab:published}. With strict masks every difference in the table changes by at most
0.1 mAD.

\paragraph{Noise draws (a).}
At the same cost (20 calls), one antithetic pair outperforms two independent noise draws on all three datasets (+0.07, +0.16 and +0.14 mAD)
and gains 0.19 to 0.44 mAD over a single draw (10 calls). Four pairs, at four times the cost, add nothing.

\paragraph{Channel standardization (b).}
Replacing \cref{eq:dj} by the plain mean of the squared residual over channels, divided by its normal mean at each level, lowers
mAD by 0.34, 0.19 and 0.23, mostly in pixel AP. Channel precision differs widely: within each noisy-half level ($t = 0.05$, 0.24, 0.48), the normal residual
variance $v_{j,c}$ of the 99th-percentile channel is 18 to 39 times that of the 1st-percentile channel. Estimating the variances on the training images instead of the held-out ones changes
mAD by at most 0.02 (\cref{sec:supp_channel}).

\paragraph{Reading the whole path (c, d).}
No single level is best across datasets (\cref{fig:levels}, full image). Used alone, the best of the 10 levels is $j = 3$
($t = 0.24$), $j = 5$ ($t = 0.43$) and $j = 6$ ($t = 0.52$) on MVTec AD, VisA and BTAD respectively. The best level on MVTec AD is 0.66 and 0.57 points below \method on VisA and BTAD. The plain average needs no level selection, outperforms
every single level on VisA and BTAD and is only 0.17 below the best single level on MVTec AD. Weighting the levels by their normal error $E(j)$ gains
0.31 on MVTec AD but loses 0.43 on VisA and 0.31 mAD on BTAD. Twenty levels, at twice the cost, match ten within 0.04 mAD, and ten levels
shifted by half a step match them within 0.10. Five levels (10 calls, 21\,ms) stay within 0.11, but performance then depends on which five levels are used (0.30
mAD spread on MVTec AD, full image), so we use ten.

\paragraph{Denoiser (e).}
On a $16\times16$ patch grid, where we also trained U-Nets with the same recipe, DiT-B is 1.0 to 2.4 mAD points above three U-Nets on MVTec AD, including those of ADM~\cite{dhariwal2021adm} and Flow
Mismatching~\cite{chen2026fmm}, and 3.5 above a wide U-Net on VisA. Without attention, where each patch is predicted from itself alone, DiT-B loses 0.84 mAD points,
and the $32\times32$ grid of our main model adds 2.3 points on MVTec AD.

\section{Conclusion}
\label{sec:conclusion}

\method turns a flow-matching model of normal features into an anomaly detector without selecting a noise level. It uses one
antithetic noise pair per level and averages channel-standardized residuals over the entire noise path. Each of the three components is
simple and has a clear motivation, and together they place one model per dataset, without category labels, ahead of the strongest
multi-class methods on three benchmarks under a common protocol. With strict masks and the same metric code for all methods, its mAD is
0.82, 1.58 and 1.40 points above the stronger baseline on MVTec AD, VisA and BTAD, and the paired bootstrap places every one of these
differences above zero. The pair also makes the maps nearly independent of the noise seed (correlation 0.997 between seeds on
MVTec AD, against 0.954 with one draw, \cref{sec:supp_pair}).

\paragraph{Limitations.}
\method measures the average residual, so an anomaly that appears only as prediction instability under noise, rather than as a shift in the mean prediction, can be missed (\cref{sec:supp_pair}). It requires 20 network calls per image (36\,ms including the encoder).
Five levels would halve this cost, but the result then depends on which levels are read (\cref{sec:exp_ablation}). Its maps are as coarse as the $32\times32$ patch grid, and on MVTec AD, where
image-level detection is saturated, its gains are at pixel level only.
{
    \small
    \bibliographystyle{ieeenat_fullname}
    \bibliography{main}

\begin{thebibliography}{42}
\providecommand{\natexlab}[1]{#1}
\providecommand{\url}[1]{\texttt{#1}}
\expandafter\ifx\csname urlstyle\endcsname\relax
  \providecommand{\doi}[1]{doi: #1}\else
  \providecommand{\doi}{doi: \begingroup \urlstyle{rm}\Url}\fi

\bibitem[Bergmann et~al.(2019)Bergmann, Fauser, Sattlegger, and
  Steger]{bergmann2019mvtec}
Paul Bergmann, Michael Fauser, David Sattlegger, and Carsten Steger.
\newblock {MVTec AD} -- a comprehensive real-world dataset for unsupervised
  anomaly detection.
\newblock In \emph{CVPR}, 2019.

\bibitem[Bergmann et~al.(2021)Bergmann, Batzner, Fauser, Sattlegger, and
  Steger]{bergmann2021mvtecijcv}
Paul Bergmann, Kilian Batzner, Michael Fauser, David Sattlegger, and Carsten
  Steger.
\newblock The {MVTec} anomaly detection dataset: A comprehensive real-world
  dataset for unsupervised anomaly detection.
\newblock \emph{International Journal of Computer Vision}, 129\penalty0
  (4):\penalty0 1038--1059, 2021.

\bibitem[Bishop(2006)]{bishop2006prml}
Christopher~M. Bishop.
\newblock \emph{Pattern Recognition and Machine Learning}.
\newblock Springer, 2006.

\bibitem[Chen et~al.(2026)Chen, Moradi, Paynabar, and Yan]{chen2026fmm}
Shengzhe Chen, Mehrdad Moradi, Kamran Paynabar, and Hao Yan.
\newblock Flow mismatching: Unsupervised anomaly detection via velocity
  discrepancies in flow matching models.
\newblock \emph{arXiv preprint arXiv:2605.23070}, 2026.

\bibitem[Darcet et~al.(2024)Darcet, Oquab, Mairal, and
  Bojanowski]{darcet2024registers}
Timoth{\'e}e Darcet, Maxime Oquab, Julien Mairal, and Piotr Bojanowski.
\newblock Vision transformers need registers.
\newblock In \emph{ICLR}, 2024.

\bibitem[Defard et~al.(2021)Defard, Setkov, Loesch, and
  Audigier]{defard2021padim}
Thomas Defard, Aleksandr Setkov, Angelique Loesch, and Romaric Audigier.
\newblock {PaDiM}: A patch distribution modeling framework for anomaly
  detection and localization.
\newblock In \emph{ICPR Workshops}, 2021.

\bibitem[Deng and Li(2022)]{deng2022rd4ad}
Hanqiu Deng and Xingyu Li.
\newblock Anomaly detection via reverse distillation from one-class embedding.
\newblock In \emph{CVPR}, 2022.

\bibitem[Dhariwal and Nichol(2021)]{dhariwal2021adm}
Prafulla Dhariwal and Alexander Nichol.
\newblock Diffusion models beat {GANs} on image synthesis.
\newblock In \emph{NeurIPS}, 2021.

\bibitem[Efron and Tibshirani(1993)]{efron1993bootstrap}
Bradley Efron and Robert~J. Tibshirani.
\newblock \emph{An Introduction to the Bootstrap}.
\newblock Chapman and Hall, 1993.

\bibitem[Esser et~al.(2024)Esser, Kulal, Blattmann, Entezari, M{\"u}ller,
  Saini, Levi, Lorenz, Sauer, Boesel, et~al.]{esser2024sd3}
Patrick Esser, Sumith Kulal, Andreas Blattmann, Rahim Entezari, Jonas
  M{\"u}ller, Harry Saini, Yam Levi, Dominik Lorenz, Axel Sauer, Frederic
  Boesel, et~al.
\newblock Scaling rectified flow transformers for high-resolution image
  synthesis.
\newblock In \emph{ICML}, 2024.

\bibitem[Graham et~al.(2023)Graham, Pinaya, Tudosiu, Nachev, Ourselin, and
  Cardoso]{graham2023ood}
Mark~S. Graham, Walter H.~L. Pinaya, Petru-Daniel Tudosiu, Parashkev Nachev,
  Sebastien Ourselin, and M.~Jorge Cardoso.
\newblock Denoising diffusion models for out-of-distribution detection.
\newblock In \emph{CVPR Workshops}, 2023.

\bibitem[Gudovskiy et~al.(2022)Gudovskiy, Ishizaka, and
  Kozuka]{gudovskiy2022cflow}
Denis Gudovskiy, Shun Ishizaka, and Kazuki Kozuka.
\newblock {CFLOW-AD}: Real-time unsupervised anomaly detection with
  localization via conditional normalizing flows.
\newblock In \emph{WACV}, 2022.

\bibitem[Guo et~al.(2025)Guo, Lu, Zhang, Chen, Li, and Liao]{guo2025dinomaly}
Jia Guo, Shuai Lu, Weihang Zhang, Fang Chen, Huiqi Li, and Hongen Liao.
\newblock Dinomaly: The less is more philosophy in multi-class unsupervised
  anomaly detection.
\newblock In \emph{CVPR}, 2025.

\bibitem[Hammersley and Morton(1956)]{hammersley1956antithetic}
J.~M. Hammersley and K.~W. Morton.
\newblock A new {Monte Carlo} technique: Antithetic variates.
\newblock \emph{Mathematical Proceedings of the Cambridge Philosophical
  Society}, 52\penalty0 (3):\penalty0 449--475, 1956.

\bibitem[He et~al.(2024{\natexlab{a}})He, Bai, Zhang, He, Chen, Gan, Wang, Li,
  Tian, and Xie]{he2024mambaad}
Haoyang He, Yuhu Bai, Jiangning Zhang, Qingdong He, Hongxu Chen, Zhenye Gan,
  Chengjie Wang, Xiangtai Li, Guanzhong Tian, and Lei Xie.
\newblock {MambaAD}: Exploring state space models for multi-class unsupervised
  anomaly detection.
\newblock In \emph{NeurIPS}, 2024{\natexlab{a}}.

\bibitem[He et~al.(2024{\natexlab{b}})He, Zhang, Chen, Chen, Li, Chen, Wang,
  Wang, and Xie]{he2024diad}
Haoyang He, Jiangning Zhang, Hongxu Chen, Xuhai Chen, Zhishan Li, Xu Chen,
  Yabiao Wang, Chengjie Wang, and Lei Xie.
\newblock {DiAD}: A diffusion-based framework for multi-class anomaly
  detection.
\newblock In \emph{AAAI}, 2024{\natexlab{b}}.

\bibitem[Ho et~al.(2020)Ho, Jain, and Abbeel]{ho2020ddpm}
Jonathan Ho, Ajay Jain, and Pieter Abbeel.
\newblock Denoising diffusion probabilistic models.
\newblock In \emph{NeurIPS}, 2020.

\bibitem[Jia et~al.(2025)Jia, Liu, Song, Yuan, Shen, and
  Wang]{jia2025antithetic}
Jing Jia, Sifan Liu, Bowen Song, Wei Yuan, Liyue Shen, and Guanyang Wang.
\newblock Antithetic noise in diffusion models.
\newblock \emph{arXiv preprint arXiv:2506.06185}, 2025.

\bibitem[Kay(1998)]{kay1998detection}
Steven~M. Kay.
\newblock \emph{Fundamentals of Statistical Signal Processing, Volume {II}:
  Detection Theory}.
\newblock Prentice Hall, 1998.

\bibitem[Li and He(2025)]{li2025jit}
Tianhong Li and Kaiming He.
\newblock Back to basics: Let denoising generative models denoise.
\newblock \emph{arXiv preprint arXiv:2511.13720}, 2025.

\bibitem[Lipman et~al.(2022)Lipman, Chen, Ben-Hamu, Nickel, and
  Le]{lipman2022flow}
Yaron Lipman, Ricky~TQ Chen, Heli Ben-Hamu, Maximilian Nickel, and Matt Le.
\newblock Flow matching for generative modeling.
\newblock \emph{arXiv preprint arXiv:2210.02747}, 2022.

\bibitem[Liu et~al.(2023)Liu, Gong, and Liu]{liu2023rectified}
Xingchao Liu, Chengyue Gong, and Qiang Liu.
\newblock Flow straight and fast: Learning to generate and transfer data with
  rectified flow.
\newblock In \emph{ICLR}, 2023.

\bibitem[Loshchilov and Hutter(2017)]{loshchilov2017decoupled}
Ilya Loshchilov and Frank Hutter.
\newblock Decoupled weight decay regularization.
\newblock \emph{arXiv preprint arXiv:1711.05101}, 2017.

\bibitem[Lu et~al.(2023)Lu, Wu, Tian, Wang, Chen, Liu, and Hu]{lu2023hvqtrans}
Ruiying Lu, YuJie Wu, Long Tian, Dongsheng Wang, Bo Chen, Xiyang Liu, and
  Ruimin Hu.
\newblock Hierarchical vector quantized transformer for multi-class
  unsupervised anomaly detection.
\newblock In \emph{NeurIPS}, 2023.

\bibitem[Luo et~al.(2025)Luo, Cao, Yao, Zhang, Lou, Cheng, Shen, and
  Yu]{luo2025inpformer}
Wei Luo, Yunkang Cao, Haiming Yao, Xiaotian Zhang, Jianan Lou, Yuqi Cheng,
  Weiming Shen, and Wenyong Yu.
\newblock Exploring intrinsic normal prototypes within a single image for
  universal anomaly detection.
\newblock In \emph{CVPR}, 2025.

\bibitem[Mahmood et~al.(2021)Mahmood, Oliva, and Styner]{mahmood2021msma}
Ahsan Mahmood, Junier Oliva, and Martin Styner.
\newblock Multiscale score matching for out-of-distribution detection.
\newblock In \emph{ICLR}, 2021.

\bibitem[Malhotra et~al.(2016)Malhotra, Ramakrishnan, Anand, Vig, Agarwal, and
  Shroff]{malhotra2016encdec}
Pankaj Malhotra, Anusha Ramakrishnan, Gaurangi Anand, Lovekesh Vig, Puneet
  Agarwal, and Gautam Shroff.
\newblock {LSTM}-based encoder-decoder for multi-sensor anomaly detection.
\newblock In \emph{ICML Anomaly Detection Workshop}, 2016.

\bibitem[Mishra et~al.(2021)Mishra, Verk, Fornasier, Piciarelli, and
  Foresti]{mishra2021vtadl}
Pankaj Mishra, Riccardo Verk, Daniele Fornasier, Claudio Piciarelli, and
  Gian~Luca Foresti.
\newblock {VT-ADL}: A vision transformer network for image anomaly detection
  and localization.
\newblock In \emph{IEEE International Symposium on Industrial Electronics
  (ISIE)}, 2021.

\bibitem[Mousakhan et~al.(2024)Mousakhan, Brox, and Tayyub]{mousakhan2024ddad}
Arian Mousakhan, Thomas Brox, and Jawad Tayyub.
\newblock Anomaly detection with conditioned denoising diffusion models.
\newblock In \emph{German Conference on Pattern Recognition (GCPR)}, 2024.

\bibitem[Oquab et~al.(2024)Oquab, Darcet, Moutakanni, Vo, Szafraniec, Khalidov,
  Fernandez, Haziza, Massa, El-Nouby, et~al.]{oquab2024dinov2}
Maxime Oquab, Timoth{\'e}e Darcet, Th{\'e}o Moutakanni, Huy Vo, Marc
  Szafraniec, Vasil Khalidov, Pierre Fernandez, Daniel Haziza, Francisco Massa,
  Alaaeldin El-Nouby, et~al.
\newblock {DINOv2}: Learning robust visual features without supervision.
\newblock \emph{Transactions on Machine Learning Research}, 2024.

\bibitem[Owen(2013)]{owen2013mc}
Art~B. Owen.
\newblock Monte carlo theory, methods and examples, 2013.
\newblock Online book, chapter 8 (antithetic sampling).

\bibitem[Peebles and Xie(2023)]{peebles2023dit}
William Peebles and Saining Xie.
\newblock Scalable diffusion models with transformers.
\newblock In \emph{ICCV}, 2023.

\bibitem[Ribeiro et~al.(2027)Ribeiro, Akdag, and
  Bondarev]{ribeiro2027flownomaly}
Bernardo~Perrone Ribeiro, Erkut Akdag, and Egor Bondarev.
\newblock Flownomaly: Single-step conditional-mean recovery for few-shot
  anomaly detection.
\newblock In \emph{WACV}, 2027.

\bibitem[Rippel et~al.(2021)Rippel, Mertens, and Merhof]{rippel2020gaussian}
Oliver Rippel, Patrick Mertens, and Dorit Merhof.
\newblock Modeling the distribution of normal data in pre-trained deep features
  for anomaly detection.
\newblock In \emph{ICPR}, 2021.

\bibitem[Roth et~al.(2022)Roth, Pemula, Zepeda, Sch{\"o}lkopf, Brox, and
  Gehler]{roth2022patchcore}
Karsten Roth, Latha Pemula, Joaquin Zepeda, Bernhard Sch{\"o}lkopf, Thomas
  Brox, and Peter Gehler.
\newblock Towards total recall in industrial anomaly detection.
\newblock In \emph{CVPR}, 2022.

\bibitem[Sakai et~al.(2026)Sakai, He, Gu, Sigal, and Hasegawa]{sakai2026invad}
Shunsuke Sakai, Xiangteng He, Chunzhi Gu, Leonid Sigal, and Tatsuhito Hasegawa.
\newblock {InvAD}: Inversion-based reconstruction-free anomaly detection with
  diffusion models.
\newblock In \emph{CVPR}, 2026.

\bibitem[Wu et~al.(2024)Wu, Fan, Zhou, Yu, Deng, Zou, and Lin]{wu2024mdps}
Di Wu, Shicai Fan, Xue Zhou, Li Yu, Yuzhong Deng, Jianxiao Zou, and Baihong
  Lin.
\newblock Unsupervised anomaly detection via masked diffusion posterior
  sampling.
\newblock In \emph{IJCAI}, 2024.

\bibitem[Wyatt et~al.(2022)Wyatt, Leach, Schmon, and
  Willcocks]{wyatt2022anoddpm}
Julian Wyatt, Adam Leach, Sebastian~M. Schmon, and Chris~G. Willcocks.
\newblock {AnoDDPM}: Anomaly detection with denoising diffusion probabilistic
  models using simplex noise.
\newblock In \emph{CVPR Workshops}, 2022.

\bibitem[You et~al.(2022)You, Cui, Shen, Yang, Lu, Zheng, and Le]{you2022uniad}
Zhiyuan You, Lei Cui, Yujun Shen, Kai Yang, Xin Lu, Yu Zheng, and Xinyi Le.
\newblock A unified model for multi-class anomaly detection.
\newblock In \emph{NeurIPS}, 2022.

\bibitem[Yu et~al.(2021)Yu, Zheng, Wang, Li, Wu, Zhao, and Wu]{yu2021fastflow}
Jiawei Yu, Ye Zheng, Xiang Wang, Wei Li, Yushuang Wu, Rui Zhao, and Liwei Wu.
\newblock {FastFlow}: Unsupervised anomaly detection and localization via {2D}
  normalizing flows.
\newblock \emph{arXiv preprint arXiv:2111.07677}, 2021.

\bibitem[Zhang et~al.(2024)Zhang, He, Gan, He, Cai, Xue, Wang, Wang, Xie, and
  Liu]{zhang2024ader}
Jiangning Zhang, Haoyang He, Zhenye Gan, Qingdong He, Yuxuan Cai, Zhucun Xue,
  Yabiao Wang, Chengjie Wang, Lei Xie, and Yong Liu.
\newblock A comprehensive library for benchmarking multi-class visual anomaly
  detection.
\newblock \emph{arXiv preprint arXiv:2406.03262}, 2024.

\bibitem[Zou et~al.(2022)Zou, Jeong, Pemula, Zhang, and Dabeer]{zou2022visa}
Yang Zou, Jongheon Jeong, Latha Pemula, Dongqing Zhang, and Onkar Dabeer.
\newblock {SPot-the-Difference} self-supervised pre-training for anomaly
  detection and segmentation.
\newblock In \emph{ECCV}, 2022.

\end{thebibliography}
}

\clearpage
\appendix

This appendix gives the details that the main text refers to, in the order in which it refers to them. \Cref{tab:supp_notation}
lists the notation, which is the same as in the main text.

\begin{table}[t]
\centering
\footnotesize
\setlength{\tabcolsep}{3pt}
\renewcommand{\arraystretch}{1.12}
\begin{tabular}{@{}p{0.2\linewidth}p{0.77\linewidth}@{}}
\toprule
Symbol & Meaning \\
\midrule
$x$ & DINOv2 features of a test image, a grid of patch features with $|C| = 768$ channels per patch. In \cref{sec:supp_levels}, the feature vector of a single patch. \\
$t \in [0, 1]$ & Noise level. $t = 1$ is clean data and $t = 0$ pure noise. \\
$\epsilon \sim \mathcal{N}(0, I)$ & One sample (draw) of Gaussian noise. \\
$x_t = t\,x + (1-t)\,\epsilon$ & Noisy features (\mEqPath). \\
$f_\theta(x_t, t)$ & Trained flow model (DiT). Its output $\hat{x}$ is a prediction of the clean features $x$. \\
$f^\star(x_t, t)$ & Optimal prediction, the posterior mean $\mathbb{E}[x \mid x_t]$, which a perfectly trained model would output. \\
$r_t(\epsilon)$ & Residual of one draw, $f_\theta(x_t, t) - x$ (\mEqResidual). \\
$b_t$ & Mean residual over draws, $\mathbb{E}_\epsilon\, r_t(\epsilon)$, the quantity that \method estimates at each level. \\
$g,\ g_o,\ g_e$ & Draw error $g(\epsilon) = r_t(\epsilon) - b_t$, its odd and its even part (\cref{sec:supp_pair}). \\
$V_o,\ V_e,\ \rho$ & Variances of the odd and the even part, and the odd share $\rho = V_o/(V_o + V_e)$. \\
$\epsilon_\pm,\ Z_\pm$ & Antithetic pair $\epsilon_+ = \epsilon$, $\epsilon_- = -\epsilon$, and the noisy inputs $Z_\pm = t\,x + (1-t)\,\epsilon_\pm$. \\
$\bar{r}_t$ & Residual of the pair mean, $\frac{1}{2}[f_\theta(Z_+, t) + f_\theta(Z_-, t)] - x$ (\mEqPair). \\
$T,\ t_j$ & Number of levels of \method, $T = 10$, and the levels $t_j = (2j-1)/(2T+1)$, $j = 1, \dots, T$. \\
$\bar{r}_j,\ \bar{r}_{j,c}$ & Pair-mean residual at level $t_j$, and its value in channel $c$. \\
$v_{j,c}$ & Variance of $\bar{r}_{j,c}$ over the patches of held-out normal images (normal error of channel $c$ at level $t_j$). \\
$d_j$ & Standardized residual of level $t_j$, $\frac{1}{|C|}\sum_c \bar{r}_{j,c}^{\,2}/v_{j,c}$ (\mEqDj). Its mean on normal patches is about 1. \\
$S$ & Anomaly map, $(\frac{1}{T}\sum_j d_j)^{1/2}$ (\mEqScore). \\
mAD & Mean of the seven detection and localization metrics (\mSecSetup). \\
\bottomrule
\end{tabular}
\caption{\textbf{Notation}, as in the main text.}
\label{tab:supp_notation}
\end{table}

\section{Flow model}
\label{sec:supp_arch}

\begin{figure*}[t]
\centering
\includegraphics[width=0.62\textwidth]{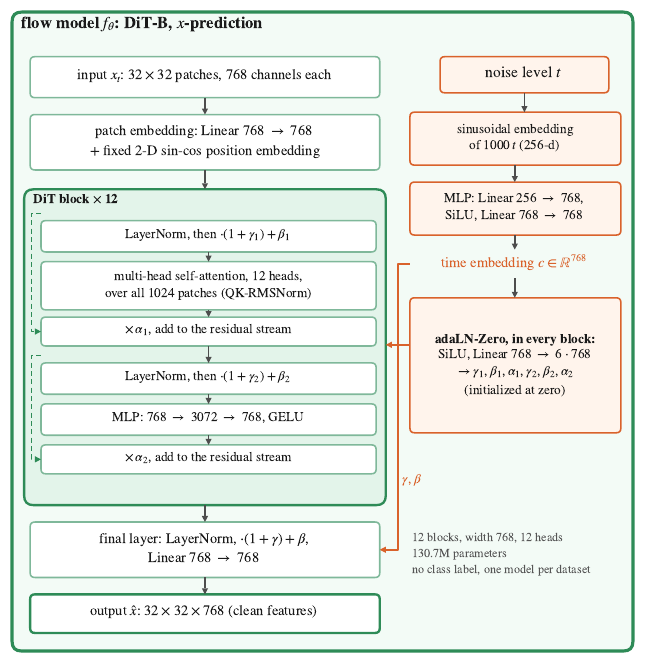}
\caption{\textbf{The flow model $f_\theta$}, a DiT-B that predicts the clean features ($x$-prediction). Green: the path of the patch
features. Orange: the conditioning on the noise level $t$. Dashed: residual connections.}
\label{fig:supp_dit}
\end{figure*}

\Cref{fig:supp_dit} shows the flow model $f_\theta$ of \mSecFm{}. It is a DiT-B~\cite{peebles2023dit} that works directly on the
$32\times32$ grid of patch features, so each of the 1024 patches is one input of the transformer. A linear layer embeds each
768-channel patch, and a fixed two-dimensional sine-cosine position embedding is added. Twelve DiT blocks follow, each with
self-attention over all 1024 patches and a two-layer perceptron (MLP). The noise level $t$ enters through a sinusoidal embedding and a
small MLP, and it modulates every block through adaptive layer normalization with zero initialization (adaLN-Zero): a linear layer
maps the time embedding to scales $\gamma$, shifts $\beta$ and gates $\alpha$ that rescale the normalized features of the block, and it
starts at zero so that every block is the identity at initialization. A final layer maps every patch back to 768 channels, the
prediction $\hat{x}$. The model has no class input, and one model is trained per dataset on the normal images of all categories.

\section{What one noise level sees}
\label{sec:supp_levels}

\mSecResidual{} explains in words why the noise level decides which deviations stay in the residual, and \mFigGauss{} illustrates
it in two dimensions. Here we work this out for an idealized model in which the normal patch features are Gaussian and the
prediction is optimal. Real DINOv2 features are not Gaussian and a trained DiT is not the optimal predictor, so this section gives the
intuition behind the hypothesis of \mSecResidual{}, not a proof that it holds on real data. The evidence on real data is empirical
(\mFigLevelEx{} and \mFigLevels{}).

\paragraph{Set-up.}
We look at one patch, so here $x \in \mathbb{R}^{|C|}$ is the feature vector of a single patch. Normal patches follow
$x \sim \mathcal{N}(\mu, \Sigma)$, with mean $\mu$ and covariance $\Sigma$. We write $\lambda_i$ and $u_i$ for the eigenvalues and
the unit eigenvectors of $\Sigma$. The eigenvalue $\lambda_i$ is the variance of normal patches along the direction $u_i$: large for
a direction in which normal patches vary a lot (a \emph{loose} direction) and small for one in which they hardly vary (a
\emph{stable} direction), as in \mFigGauss{}. Instead of the trained model $f_\theta$ we use the optimal prediction
$f^\star(x_t, t) = \mathbb{E}[x \mid x_t]$, the posterior mean that a perfectly trained model outputs (\mSecFm). The residual of one
draw is then $r_t(\epsilon) = f^\star(x_t, t) - x$, and its mean over draws is $b_t = \mathbb{E}_\epsilon\, r_t(\epsilon)$.

\paragraph{The noise on the scale of the features.}
Dividing \mEqPath{} by $t$ gives $x_t/t = x + \frac{1-t}{t}\,\epsilon$. Up to this rescaling, the model sees the clean features plus
Gaussian noise of variance
\begin{equation}
\nu_t = \frac{(1-t)^2}{t^2}
\label{eq:supp_nu}
\end{equation}
in every direction. So $\nu_t$ is the noise variance measured on the scale of the features: 361 at $t = 0.05$, 1 at $t = 0.5$ and
0.003 at $t = 0.95$.

\paragraph{Optimal prediction.}
The features $x$ and the noisy features $x_t$ are jointly Gaussian, with covariance $\mathrm{Cov}(x, x_t) = t\,\Sigma$ and
$\mathrm{Var}(x_t) = t^2\Sigma + (1-t)^2 I = t^2(\Sigma + \nu_t I)$, where $I$ is the identity matrix. The conditional mean of a
Gaussian~\cite{bishop2006prml} then gives
\begin{equation}
f^\star(x_t, t) = \mu + \Sigma\,(\Sigma + \nu_t I)^{-1}\,(x_t/t - \mu),
\label{eq:supp_gauss_pred}
\end{equation}
which is affine in $x_t$, and hence in $\epsilon$. This is the standard posterior mean of a linear Gaussian model, the same
shrinkage as a Wiener filter.

\paragraph{How much of each direction a level keeps.}
Averaging \cref{eq:supp_gauss_pred} over $\epsilon$ replaces $x_t/t$ by $x$, so the mean residual is
$b_t = \Sigma(\Sigma + \nu_t I)^{-1}(x - \mu) - (x - \mu) = -\,\nu_t(\Sigma + \nu_t I)^{-1}(x - \mu)$. Along each direction $u_i$,
the deviation of the patch from the normal mean, $x - \mu$, is therefore multiplied by $-\kappa_i$, with the \emph{keep factor}
\begin{equation}
\kappa_i = \frac{\nu_t}{\nu_t + \lambda_i} .
\label{eq:supp_keep}
\end{equation}
The keep factor is close to 1 where the normal variation is much smaller than the noise ($\lambda_i \ll \nu_t$). There the model
cannot read the value from its noisy input and predicts the normal one, so the deviation stays in the residual. It is close to 0
where the normal variation is much larger than the noise ($\lambda_i \gg \nu_t$). There the model reads the value off its input and
copies it, so the deviation leaves the residual. Each level is thus a soft cut-off on the normal variation: heavy noise (large
$\nu_t$) keeps the deviations along every direction, and light noise keeps them only along stable directions.

\paragraph{Which level shows a defect best.}
To compare levels we need a measure of how well a defect stands out. For any anomaly score $s$ of a patch, we call
\emph{separation} the increase of its mean caused by the defect, divided by its standard deviation over normal patches. This is the
square root of the deflection coefficient used in detection theory~\cite{kay1998detection}. Here we use
the plain squared mean residual, $s = \|b_t\|^2$, without the channel standardization of \method. The end of this section shows
what changes with it. For a normal patch, write $x - \mu = \sum_i \sqrt{\lambda_i}\, z_i u_i$ with independent
$z_i \sim \mathcal{N}(0, 1)$. Then $\|b_t\|^2 = \sum_i \kappa_i^2 \lambda_i z_i^2$, whose mean is $\sum_i \kappa_i^2 \lambda_i$ and
whose variance is $2\sum_i \kappa_i^4 \lambda_i^2$. A defect that moves the patch by $\delta$ along one direction $u_k$ raises the
mean by $\kappa_k^2 \delta^2$ (the cross term has zero mean). Its separation is therefore $\kappa_k^2\delta^2/(2\sum_i \kappa_i^4
\lambda_i^2)^{1/2}$. Inserting \cref{eq:supp_keep} and dividing the numerator and the denominator by $\nu_t^2$ gives, with
$\nu = \nu_t$,
\begin{equation}
D_k(\nu) = \frac{\delta^2/(\nu + \lambda_k)^2}{\sqrt{2\sum_i \lambda_i^2/(\nu + \lambda_i)^4}} .
\label{eq:supp_sep}
\end{equation}
Taking the logarithm and differentiating with respect to $\nu$,
\begin{equation}
\frac{d \log D_k}{d \nu} = 2\Big[\sum_i \omega_i \frac{1}{\nu + \lambda_i} - \frac{1}{\nu + \lambda_k}\Big],
\label{eq:supp_dsep}
\end{equation}
with weights $\omega_i \propto \lambda_i^2/(\nu + \lambda_i)^4$ that sum to one. Lighter noise means smaller $\nu$. For a defect
along the most stable direction ($\lambda_k$ the smallest eigenvalue), $1/(\nu + \lambda_k)$ is the largest term, the bracket is never
positive, and $D_k$ grows as the noise gets lighter: this defect is shown best by the lightest level. For a defect along the loosest
direction the bracket is never negative, and the defect is shown best by the heaviest level. A direction in between is favored by
lighter noise wherever $1/(\nu + \lambda_k)$ exceeds its weighted average over all directions. The posterior mean and its keep
factors are textbook results. The separation analysis \cref{eq:supp_sep,eq:supp_dsep} is our own, for this idealized model.

\paragraph{A numerical example.}
Take two directions, a stable one, S, with normal variance $\lambda_S = 0.01$, and a loose one, L, with $\lambda_L = 1$. At heavy
noise ($t = 0.05$, $\nu_t = 361$) both keep factors are about 1. The residual keeps a defect along S, but also the normal variation
along L, whose variance is a hundred times larger (its spread ten times larger), so a small defect along S is lost. At light noise ($t = 0.9$, $\nu_t \approx 0.012$) the
keep factor of L is about 0.01, so its normal variation disappears from the residual, while S keeps about half of its deviation
($\kappa_S \approx 0.55$), and the defect along S now stands out. A defect along L, however, is copied together with the normal
variation of L at light noise, and it is visible only at heavy noise.

\paragraph{With channel standardization.}
The analysis above is for the plain squared residual. \method divides each channel by its normal variance (\mEqDj), and in this
idealized model that division undoes the keep factors. Along a direction $u_i$, the mean residual is $-\kappa_i$ times the deviation
of the patch, and its variance over normal patches is $\kappa_i^2\lambda_i$. Dividing the square of the first by the second leaves
the squared deviation divided by $\lambda_i$, which is the same at every noise level. With the full covariance of the residual
(\cref{sec:supp_channel}) this holds exactly: the standardized score is then the squared Mahalanobis distance of the patch from the
normal mean, at every level. With the per-channel division of \method it holds whenever the channels are aligned with the directions
$u_i$. In the idealized model, the standardized score therefore does not depend on the noise level at all.

On real data it does. Single levels of \method differ by up to 7.6 mAD (\mFigLevels{}), and the two defects of \mFigLevelEx{} are
clearest at opposite ends of the path. This level dependence must come from what the idealized model leaves out. Real DINOv2
features are not Gaussian, so the optimal prediction is not linear and does not rescale each direction by a fixed factor. The
prediction of a patch also uses its neighbours, which are noised as well, so the relevant directions mix patches and channels,
while \method standardizes each channel of each patch separately. And the trained model has errors that differ between levels and
between normal and defective patches. The keep factors of this section therefore describe the plain residual, and the picture of
stable and loose directions in \mSecResidual{} is our hypothesis for how these effects act on real data, not a derivation of the
behaviour of \method.

\paragraph{Real defects.}
On real features these directions are not known, but the same picture is our hypothesis for the two bottles of \mFigLevelEx{}. A
defect that is clearest at heavy noise, such as the broken rim, would change the patch along directions in which normal patches vary
a lot, like L, so that light noise copies it. A defect that is clearest at light noise, such as the contaminated base, would change
directions in which normal patches hardly vary, like S, and be hidden at heavy noise by the normal variation of the other directions.

\section{Combining levels}
\label{sec:supp_combine}

\method averages the standardized residuals $d_j$ of its $T$ levels with equal weights, $S^2 = \frac{1}{T}\sum_j d_j$ (\mEqScore),
and the square root does not change which patches score higher. The following statement compares
how well such an average shows a defect with how well the single levels show it. We use the separation of
\cref{sec:supp_levels}: for one patch, let level $j$ have normal mean 1 (as $d_j$ does), normal standard deviation $\tau_j$, and
mean increase $\Delta_j$ under the defect, so that this level alone has separation $D_j = \Delta_j/\tau_j$.

\begin{proposition}[Combining levels]
\label{prop:combine}
For weights $w_j > 0$ with $\sum_j w_j \Delta_j \ge 0$, the separation of the combined score $\sum_j w_j d_j$ is at least
$\sum_j \pi_j D_j$, a weighted mean of the single-level separations with weights $\pi_j = w_j \tau_j / \sum_i w_i \tau_i$.
\end{proposition}
\begin{proof}
The defect raises the mean of $\sum_j w_j d_j$ by $\sum_j w_j \Delta_j \ge 0$. The standard deviation of a sum is at most the sum of
the standard deviations (the triangle inequality for standard deviations, which follows from the Cauchy-Schwarz inequality), so the
normal standard deviation of $\sum_j w_j d_j$ is at most $\sum_j w_j \tau_j$, because all $w_j > 0$. Since the mean increase is not
negative, the separation is therefore at least $\sum_j w_j \Delta_j / \sum_i w_i \tau_i = \sum_j \pi_j D_j$.
\end{proof}
\Cref{prop:combine} is our own short observation. Its only tool is the triangle inequality for standard deviations.

For \method, $w_j = 1/T$. The statement says that the average shows a defect at least as well as a weighted mean of the single
levels. A defect that is clear at only a few levels is diluted by the levels where it is not visible, but it is not lost. The bound
is reached only when the normal fluctuations of all levels are perfectly positively correlated, and the less correlated they are, the better
the average does. In \mFigLevelEx{}, two defects that are each clear at one end of the path both stay visible in the average.

\section{The antithetic pair}
\label{sec:supp_pair}

This section gives the formal statement behind \mSecPair{}, the argument for why the odd part should dominate at light noise, and
how we measured it on our models. It starts with the classical theory of antithetic sampling and the reasons it suits \method.

\paragraph{Antithetic sampling.}
Antithetic variates~\cite{hammersley1956antithetic} are a classical way to reduce the variance of a Monte Carlo estimate of an
expectation $\mathbb{E}\, h(\epsilon)$ when the distribution of $\epsilon$ is symmetric. Instead of averaging $h$ over independent
samples, one averages it over pairs $\epsilon$ and $-\epsilon$. Owen~\cite[Sec.~8.2]{owen2013mc} analyses the method by splitting $h$
into an even part, which is the same at $\epsilon$ and $-\epsilon$, and an odd part, which changes sign. The two parts are
orthogonal, the pair average cancels the odd part exactly and keeps the even part, and the pair therefore beats two independent
samples at the same cost exactly when the odd part carries more variance than the even part. Equivalently, the values at $\epsilon$
and $-\epsilon$ must be negatively correlated, which is guaranteed when $h$ is monotone in each input. The method works best when
$h$ is nearly linear, and it gives the exact answer from a single pair when $h$ is linear~\cite[Sec.~8.2]{owen2013mc}. For diffusion
models, Jia \etal~\cite{jia2025antithetic} found that samples generated from $\epsilon$ and $-\epsilon$ are strongly negatively
correlated across datasets, architectures and other generative models. They explain it with the conjecture that the learned score
is approximately affine and antisymmetric, \ie odd up to a constant shift, and they use antithetic pairs to reduce the variance of
estimated pixel-wise statistics.

\paragraph{Why it suits \method.}
At each level, \method has to estimate the mean residual $b_t = \mathbb{E}_\epsilon\, r_t(\epsilon)$, an expectation over Gaussian
noise, which is symmetric. This is exactly the setting of antithetic sampling, with $h = r_t$. The pair costs two network calls, the
same as two independent draws. It never leaves more error than a single draw (\cref{prop:pair} below). It leaves less than two
independent draws whenever the odd part dominates, which the argument below predicts at light noise and which we measured on our
MVTec AD and VisA models at all 10 levels of \method (\cref{tab:supp_oddshare_afr}). It also makes the anomaly map nearly independent of the noise seed. With five seeds, at five of
the levels of \method ($j = 1, 3, 5, 7, 9$) on MVTec AD, the maps of defective images correlate between seeds at 0.997 with the
pair, against 0.979 with two independent draws and 0.954 with one draw. In the worst case, a response that is purely even, the pair
is as good as one draw, which leaves twice the error variance of two independent draws~\cite[Sec.~8.2]{owen2013mc}.

The rest of this section restates the classical result in our notation. We fix one noise level $t$. The residual of one draw is $r_t(\epsilon)$ (\mEqResidual), and its
mean over draws, $b_t = \mathbb{E}_\epsilon\, r_t(\epsilon)$, is the quantity that \method estimates. The \emph{draw error}
$g(\epsilon) = r_t(\epsilon) - b_t$ is how far the residual of one draw lands from this mean. Its \emph{odd part}
$g_o(\epsilon) = \frac{1}{2}[g(\epsilon) - g(-\epsilon)]$ changes sign when $\epsilon$ is replaced by $-\epsilon$, its \emph{even part}
$g_e(\epsilon) = \frac{1}{2}[g(\epsilon) + g(-\epsilon)]$ does not, and $g = g_o + g_e$. We measure the size of each part by its
variance, $V_o = \mathbb{E}\|g_o\|^2$ and $V_e = \mathbb{E}\|g_e\|^2$, where $\|\cdot\|$ is the Euclidean norm over all channels.

\begin{proposition}[What the pair cancels, after~\cite{owen2013mc}]
\label{prop:pair}
The odd and the even part have zero mean and are uncorrelated, so the variance of the draw error is $V_o + V_e$. The error variance
left in the estimate of $b_t$ is $V_o + V_e$ for one draw, $(V_o + V_e)/K$ for the mean of $K$ independent draws, and $V_e$ for one
antithetic pair. With the odd share $\rho = V_o/(V_o + V_e)$, one pair leaves less error than $K$ independent draws if and only if
$\rho > 1 - 1/K$. For $K = 2$, the same cost as the pair, this is $\rho > 1/2$, \ie $V_o > V_e$.
\end{proposition}
\begin{proof}
Since $\mathbb{E}_\epsilon\, r_t(\epsilon) = b_t$, the draw error $g$ has zero mean. Because $\epsilon$ and $-\epsilon$ have the
same distribution, $\mathbb{E}\, g_o(\epsilon) = \mathbb{E}\, g_o(-\epsilon) = -\mathbb{E}\, g_o(\epsilon)$, hence $\mathbb{E}\, g_o = 0$,
and $\mathbb{E}\, g_e = \mathbb{E}\, g - \mathbb{E}\, g_o = 0$. Likewise $g_o(-\epsilon)\,g_e(-\epsilon)^\top = -g_o(\epsilon)\,
g_e(\epsilon)^\top$, so $\mathbb{E}[g_o g_e^\top] = 0$ and $\mathbb{E}\|g\|^2 = V_o + V_e$. The mean of $K$ independent draws has
error variance $(V_o + V_e)/K$. The mean of the pair is $b_t + \frac{1}{2}[g(\epsilon) + g(-\epsilon)] = b_t + g_e(\epsilon)$, whose
error variance is $V_e$. Comparing $V_e$ with $(V_o + V_e)/K$ gives the condition.
\end{proof}
\Cref{prop:pair} is the analysis of antithetic sampling by Owen~\cite[Sec.~8.2, Eqs.~(8.3) and (8.4)]{owen2013mc}, written for a
vector-valued residual and with the even and odd parts of the draw error instead of the integrand. We include the short proof so
that the supplement is self-contained. The proposition holds for any fixed weighting of the channels, such as the division by
$v_{j,c}$ of \mEqDj{}, because it holds for each channel separately and the weighted sums follow. The odd share measured below uses
this per-channel weighting.

\paragraph{The Gaussian case.}
In the Gaussian model of \cref{sec:supp_levels}, the optimal prediction \cref{eq:supp_gauss_pred} is affine in $\epsilon$, so the
draw error is exactly proportional to the noise. Its even part vanishes ($V_e = 0$), and one antithetic pair returns $b_t$ exactly,
the best case of antithetic sampling noted by Owen~\cite[Sec.~8.2]{owen2013mc}.

\paragraph{Why the odd part should dominate at light noise.}
Write $\eta = 1 - t$ for the noise scale, so that $x_t = t\,x + \eta\,\epsilon$, and expand the prediction of the trained model at
this level around the noise-free input $t\,x$:
\begin{equation}
f_\theta(t\,x + \eta\,\epsilon, t) = f_\theta(t\,x, t) + \eta\, J\epsilon + \tfrac{1}{2}\eta^2\, Q(\epsilon) + O(\eta^3).
\label{eq:supp_taylor}
\end{equation}
Here $J$ is the Jacobian of the network output with respect to its input at $t\,x$, which says how the prediction changes, to first
order, when the input moves. The term $Q(\epsilon)$ collects the second-order terms, $Q_c(\epsilon) = \epsilon^\top H_c\, \epsilon$
for output channel $c$, with $H_c$ the Hessian of that channel, which measures how much its response bends. The first-order term
changes sign with $\epsilon$ and the second-order term does not. Hence $g_o = \eta J\epsilon + O(\eta^3)$ and
$g_e = \frac{1}{2}\eta^2\,[Q(\epsilon) - \mathbb{E}\,Q] + O(\eta^3)$, so $V_o = \eta^2 \|J\|_F^2 + O(\eta^4)$, where $\|J\|_F$ is
the Frobenius norm ($\mathbb{E}\|J\epsilon\|^2 = \|J\|_F^2$ because $\mathbb{E}\,\epsilon\epsilon^\top = I$), and $V_e = O(\eta^4)$.
If $J \neq 0$, the ratio $V_e/V_o$ is $O(\eta^2)$, and the odd share tends to 1 as the noise gets lighter. This is the
\emph{nearly linear} case in which antithetic sampling works best~\cite[Sec.~8.2]{owen2013mc}, and it agrees with the approximately
affine response conjectured by Jia \etal~\cite{jia2025antithetic}. The expansion itself is our own short argument.

This argument assumes that the network $f_\theta(\cdot, t)$ is three times differentiable around $t\,x$, with derivatives that stay
bounded and a Jacobian that does not vanish as $t \to 1$, and that $\eta$ is small. It explains the trend, but
it does not give the odd share of a real model at any given level. At heavy noise the expansion does not apply at all, and the share
depends on how far the response is from linear. We therefore measure it. The method itself does not depend on the argument: by
\cref{prop:pair}, the pair never leaves more error than one draw, whatever the odd share.

\paragraph{Measuring the odd share on our models.}
We measured the odd share on the trained models of MVTec AD and VisA, for all their normal validation and test images (5{,}113
images). For each image and level we draw four antithetic pairs $(\epsilon_p, -\epsilon_p)$, $p = 1, \dots, 4$. For each patch
and channel, the half-difference $\frac{1}{2}[r_t(\epsilon_p) - r_t(-\epsilon_p)]$ equals the odd part $g_o(\epsilon_p)$, so the
mean of its square over the four pairs estimates $V_o$. The pair means $\frac{1}{2}[r_t(\epsilon_p) + r_t(-\epsilon_p)]$ equal
$b_t + g_e(\epsilon_p)$, so their sample variance over the four pairs, with the unbiased divisor 3, estimates $V_e$. Both estimates are
divided by the variance of the channel's residual for one draw, so that every channel counts equally, and averaged over the channels
and over the patches.

\Cref{tab:supp_oddshare_afr} gives the share at all 10 levels of \method, over the normal validation patches, the normal test patches
and the patches inside defects. It is above 0.5 at every level, on both models and for all three kinds of patch, with a minimum of
0.73 inside VisA defects at the heaviest level, and it is above 0.96 from $j = 5$ on. We also computed the share for every image
separately at five levels: $t = 0.05$, 0.24 and 0.71 ($j = 1$, 3 and 8 of \method) and $t = 10/21 \approx 0.48$ and
$20/21 \approx 0.95$, two levels of a 20-level grid that \method does not use. The share is at least 0.68 for every image at
$t = 0.05$ (median 0.81), at least 0.87 at $t = 0.24$, at least 0.96 at $t = 0.48$, and at least 0.99 at $t = 0.71$ and 0.95, and
normal validation and test images give the same distribution. We did not measure the odd share for BTAD.

\begin{table*}[t]
\centering
\small
\setlength{\tabcolsep}{4.5pt}
\begin{tabular}{@{}lcccccccccc@{}}
\toprule
Level $j$ of \method & 1 & 2 & 3 & 4 & 5 & 6 & 7 & 8 & 9 & 10 \\
Noise level $t_j$ & 0.05 & 0.14 & 0.24 & 0.33 & 0.43 & 0.52 & 0.62 & 0.71 & 0.81 & 0.90 \\
\midrule
MVTec AD, normal validation & 0.802 & 0.862 & 0.920 & 0.954 & 0.974 & 0.986 & 0.994 & 0.997 & 0.999 & 0.999 \\
MVTec AD, normal test & 0.804 & 0.858 & 0.917 & 0.953 & 0.974 & 0.986 & 0.994 & 0.997 & 0.999 & 0.999 \\
MVTec AD, inside defects & 0.774 & 0.818 & 0.886 & 0.938 & 0.968 & 0.985 & 0.993 & 0.998 & 0.999 & 0.999 \\
\midrule
VisA, normal validation & 0.800 & 0.865 & 0.915 & 0.945 & 0.965 & 0.980 & 0.990 & 0.996 & 0.999 & 0.999 \\
VisA, normal test & 0.800 & 0.864 & 0.915 & 0.945 & 0.965 & 0.980 & 0.990 & 0.996 & 0.999 & 0.999 \\
VisA, inside defects & 0.728 & 0.823 & 0.885 & 0.932 & 0.962 & 0.981 & 0.991 & 0.997 & 0.999 & 0.999 \\
\bottomrule
\end{tabular}
\caption{\textbf{Odd share of our models} $\rho = V_o/(V_o + V_e)$ at the 10 levels of \method, over all patches of each kind,
measured with four antithetic pairs per image and per-channel weighting (\cref{sec:supp_pair}). A share above 0.5 means that one pair
leaves less error than two independent draws (\cref{prop:pair}).}
\label{tab:supp_oddshare_afr}
\end{table*}

\paragraph{One pair for all levels.}
\method uses the same pair at every level (\mSecPair{}). \Cref{prop:pair} holds level by level, and a shared pair makes the even errors
that it leaves correlated across levels, so they could cancel less in the average over levels than the errors of a fresh pair at
each level, at the same cost. We tested this choice on all three datasets with the same models and normal statistics computed for
each choice. With a fresh antithetic pair at every level, mAD with the protocol of \mTabPublished{} is 91.25, 86.54 and 88.59 on
MVTec AD, VisA and BTAD, against 91.25, 86.57 and 88.61 with the shared pair, and the two choices differ by at most 0.04 mAD under
every protocol we use (loose masks, strict masks and the full image). The standardized residuals $d_j$ of normal test patches
correlate across levels at 0.83 (MVTec AD), 0.77 (VisA) and 0.95 (BTAD) with either choice, so this correlation comes from the
patches themselves and not from the shared noise. Sharing the pair therefore costs nothing measurable, and it makes the whole map of
an image a function of a single noise sample.

\section{Toy model of the antithetic pair}
\label{sec:supp_toy}

The toy model checks the odd share, and its effect on detection, where the optimal prediction is known exactly, so that no training
error is involved. It also shows the limitation stated in \mSecConclusion{}.

\paragraph{Set-up.}
Normal data are points in $n$ dimensions ($n = 2$, 16, 128 and 768) drawn from a mixture of 8 Gaussians with a shared diagonal
covariance. Its variances are spread log-uniformly between 0.01 and 1, so that a few coordinates are precise (low variance) and many
are loose, as with the DINOv2 channels. Noisy points are made as in \mEqPath{}. For this distribution the optimal prediction
$f^\star$ has a closed form, a mixture of the per-component formula \cref{eq:supp_gauss_pred} weighted by the posterior probability
of each component. We also train a learned denoiser, an MLP trained like our DiT (clean-data prediction, velocity loss, logit-normal
$t$, 6{,}000 steps of 2{,}048 samples), at $n = 16$ and 128. There are four kinds of anomaly: a shift along the 10\% most precise
coordinates (\emph{precise}), a shift along the 10\% loosest (\emph{loose}), a shift in a random direction (\emph{random}), and a
point midway between two component means plus normal within-component noise (\emph{between modes}). Each estimator of the mean
residual (one draw, two independent draws, one antithetic pair, or the mean of 64 independent draws as a nearly noise-free
reference) is turned into an anomaly score as in \method: the standardized residual of \mEqDj{}, with the coordinates as channels,
averaged over the levels. The toy uses 20 levels, $t = 1/21, 2/21, \dots, 20/21$, instead of the 10 of \method. The variances
$v_{j,c}$ come from 2{,}000 normal points, and each anomaly type is tested on 2{,}000 normal and 1{,}000 anomalous points, with 3
seeds. The odd share is measured with 32 antithetic pairs on 500 normal points.

\begin{table*}[t]
\centering
\small
\setlength{\tabcolsep}{6pt}
\begin{tabular}{@{}lcccccc@{}}
\toprule
Noise level $t$ & 0.05 & 0.14 & 0.24 & 0.48 & 0.71 & 0.95 \\
\midrule
exact, $n = 2$    & 1.000 & 0.999 & 0.996 & 0.979 & 0.974 & 1.000 \\
exact, $n = 16$   & 0.998 & 0.977 & 0.941 & 0.858 & 0.972 & 1.000 \\
exact, $n = 128$  & 0.957 & 0.815 & 0.720 & 1.000 & 1.000 & 1.000 \\
exact, $n = 768$  & 0.831 & 0.597 & 0.996 & 1.000 & 1.000 & 1.000 \\
learned, $n = 16$  & 0.982 & 0.971 & 0.939 & 0.859 & 0.969 & 1.000 \\
learned, $n = 128$ & 0.934 & 0.806 & 0.719 & 0.992 & 0.996 & 1.000 \\
\bottomrule
\end{tabular}
\caption{\textbf{Odd share in the toy model} $\rho = V_o/(V_o + V_e)$ of the draw error (\cref{prop:pair}) on normal points, for
the exact or the learned denoiser in $n$ dimensions, at six of the 20 levels of the toy. A share above 0.5 means that one pair
leaves less error than two independent draws.}
\label{tab:supp_oddshare}
\end{table*}

\paragraph{The odd part dominates.}
\Cref{tab:supp_oddshare} shows an odd share above 0.5 at every level and dimension, for the exact and the learned denoiser alike
(0.957 and 0.934 at the heaviest level for $n = 128$), so the property is not an artifact of the closed form. It dips at heavy noise
in high dimension, where the optimal prediction switches between mixture components as the noise changes. Such a switch is a
strongly non-linear response, and it produces an even part. Our models show shares in the same range (\cref{tab:supp_oddshare_afr}).

\begin{table*}[t]
\centering
\small
\setlength{\tabcolsep}{6pt}
\begin{tabular}{@{}lcccc@{}}
\toprule
Denoiser, $n$, anomaly & One draw & Two independent draws & One antithetic pair & 64 draws (reference) \\
\midrule
exact, 16, precise / random / loose  & 89.4 / 83.9 / 61.1 & 91.4 / 85.5 / 61.8 & 90.9 / 86.5 / 64.0 & 91.7 / 86.9 / 63.4 \\
exact, 128, precise / random / loose & 76.3 / 67.5 / 51.4 & 80.9 / 71.0 / 52.0 & 79.8 / 71.7 / 53.2 & 82.9 / 73.3 / 52.9 \\
exact, 768, precise / random / loose & 63.4 / 57.2 / 50.5 & 66.0 / 57.9 / 50.0 & 66.4 / 59.7 / 51.3 & 70.1 / 61.7 / 52.0 \\
learned, 128, precise / random / loose & 77.2 / 69.0 / 51.7 & 80.3 / 71.2 / 52.3 & 78.3 / 70.5 / 53.4 & 80.7 / 71.7 / 53.4 \\
exact, 128, between modes    & 100.0 & 99.96 & 96.99 & 94.1 \\
learned, 128, between modes  & 99.8 & 98.7 & 90.1 & 87.6 \\
\bottomrule
\end{tabular}
\caption{\textbf{Detection AUROC (\%) in the toy model} for each estimator of the mean residual, averaged over 20 levels, mean of 3
seeds. The mean of 64 independent draws is a nearly noise-free reference.}
\label{tab:supp_toydet}
\end{table*}

\paragraph{Detection.}
For precise and random shifts, which move the mean prediction, both two independent draws and the pair beat a single draw, by 0.7
to 4.6 points
(\cref{tab:supp_toydet}). Loose shifts are close to chance from $n = 128$ on, for every estimator. Between the pair and two
independent draws there is no consistent winner in the toy. With the exact denoiser the pair is ahead in 7 of the 9 shift cases and
behind for precise shifts at $n = 16$ and 128. With the learned denoiser ($n = 128$) it is behind for precise and random shifts and
ahead for loose ones. The toy therefore supports the mechanism, a dominant odd part, but not the size or the sign of the detection gain, which
we measure on real data (\mTabAblation{}, part (a)).

\paragraph{Limitation.}
For points between two modes, the evidence is the instability of the prediction itself: as the noise changes, the optimal prediction
jumps between the two components, so the residual varies strongly with $\epsilon$. The more an estimator averages over draws, the more
of this evidence it removes. The noise-free reference is lowest, and the pair, which removes the whole odd part, falls below a single
draw (\cref{tab:supp_toydet}, last two rows). Because \method measures the mean residual, an anomaly that shows only as instability
under noise can be missed (\mSecConclusion{}). On our DINOv2 models such evidence appears weak. On MVTec AD at $t = 0.48$, an anomaly
map built from the odd part alone reaches 82.2 mAD on the full image, against 90.0 for the pair-mean residual at the same level.

\section{Channel standardization}
\label{sec:supp_channel}

\mSecChannel{} divides each channel of the residual by its normal variance. This section gives a reason for this weighting and tests
its main simplification, that the channels are treated as independent. We fix one level $t_j$ and drop the index $j$, so that
$\bar{r}_c$ is channel $c$ of the pair-mean residual of a patch and $v_c$ its variance over normal patches.

\begin{proposition}[Minimax channel weights]
\label{prop:minimax}
Let the residual of a normal patch have independent channels $\bar{r}_c \sim \mathcal{N}(0, v_c)$, and let a defect shift them to
$\mathcal{N}(\delta_c, v_c)$. Consider a weighted energy $E = \sum_c a_c \bar{r}_c^{\,2}$ with weights $a_c \ge 0$, and let its
separation be $D$ as in \cref{sec:supp_levels}. Consider all defects of the same standardized size, $\sum_c \delta_c^2/v_c = \Delta^2$. The weights $a_c = 1/v_c$ maximize the
separation of the worst-separated of these defects, and they separate every such defect equally, by $\Delta^2/\sqrt{2|C|}$. With the plain energy ($a_c = 1$), the worst case is a defect in the channel with the smallest normal
variance.
\end{proposition}
\begin{proof}
Under the normal model, $\bar{r}_c^{\,2}$ has mean $v_c$ and variance $2v_c^2$, independently over channels, so $E$ has normal
standard deviation $\sqrt{2\sum_c a_c^2 v_c^2}$, and the defect raises its mean by $\sum_c a_c \delta_c^2$. With $\beta_c = a_c v_c$
and $z_c = \delta_c/\sqrt{v_c}$, the separation is $D = \sum_c \beta_c z_c^2 / \sqrt{2\sum_c \beta_c^2}$, with
$\sum_c z_c^2 = \Delta^2$. For fixed weights, the defect that minimizes $D$ puts all of $\Delta^2$ on the channel with the smallest
$\beta_c$, so the worst case is $\Delta^2 \min_c \beta_c / \sqrt{2\sum_c \beta_c^2}$. Since $\min_c \beta_c \le (\sum_c
\beta_c^2/|C|)^{1/2}$, with equality only when all $\beta_c$ are equal, the worst case is at most $\Delta^2/\sqrt{2|C|}$, which is
reached exactly when $\beta_c$ is constant, \ie $a_c \propto 1/v_c$. Then $D = \Delta^2/\sqrt{2|C|}$ for every defect of this size.
For $a_c = 1$, $\beta_c = v_c$, and the worst case, $\Delta^2\min_c v_c/\sqrt{2\sum_c v_c^2}$, is a defect in the channel with the
smallest $v_c$.
\end{proof}

\Cref{prop:minimax} is our own short result, stated with the deflection of \cref{sec:supp_levels}. Because it measures the size of
a defect in standardized units, it partly assumes the standardization it recommends, so it is best read as a consistency check. The
same weights also follow from a classical argument that does not depend on this choice: for a residual with independent Gaussian channels of known variances $v_c$ and an unknown mean shift, the
generalized likelihood ratio test~\cite{kay1998detection} maximizes the likelihood over the shift, which gives the statistic
$\max_{\delta} \log [\mathcal{N}(\bar{r} \mid \delta, V)/\mathcal{N}(\bar{r} \mid 0, V)] = \frac{1}{2}\sum_c \bar{r}_c^{\,2}/v_c$, with
$V = \mathrm{diag}(v_c)$. This is $|C|/2$ times the standardized residual of \mEqDj{}.

In words: dividing by the normal variance makes every defect of the same standardized size equally visible, whichever channels it
affects. Without it, a defect confined to the channels that the model predicts most precisely is the hardest to see, which is the case
that \mSecChannel{} illustrates with its two channels.

\paragraph{Correlated channels.}
\Cref{prop:minimax} assumes independent channels, and \mEqDj{} ignores the correlations between channels, which the residuals of DINOv2
features do have. To test whether this matters, we replace the channel variances by the full $768\times768$ covariance $R_j$ of the
pair-mean residual at each level, estimated on the same held-out normal patches. Its smallest eigenvalues are $10^4$ to $10^5$ times
below its mean eigenvalue, so we add a ridge of $10^{-3}$ times the mean eigenvalue to its diagonal before inverting it. We then use
$\frac{1}{|C|}\,\bar{r}_j^{\top} R_j^{-1} \bar{r}_j$ in place of $d_j$, with everything else as in \method and the same residuals.
With the protocol of \mTabPublished{}, mAD changes by $-0.03$ on MVTec AD (91.22 against 91.25) and by $+0.03$ on VisA (86.60 against
86.57). With strict masks (\mSecSetup{}), it changes by $-0.03$ (90.45 against 90.48) and by $+0.03$ (85.51 against 85.48). Ignoring
the correlations therefore costs nothing measurable on these two datasets, and the diagonal form needs 768 numbers per level instead
of a $768\times768$ matrix. BTAD was not tested.

\paragraph{Variances from the training images.}
\method estimates $v_{j,c}$ on held-out normal images, 10\% of the training images of each category. Estimating them instead on
the images the flow model was trained on (3{,}267, 7{,}795 and 1{,}619 images) gives the same results. With the protocol of
\mTabPublished{}, mAD is 91.25, 86.57 and 88.60 on MVTec AD, VisA and BTAD, against 91.25, 86.57 and 88.61 with the held-out
images. Under all three protocols, strict masks and the full image included, every mAD changes by at most 0.02.

\section{Mask rules}
\label{sec:supp_masks}

\mSecSetup{} evaluates on the central $392\times392$ region of the image resized to $448\times448$, resampled to $256\times256$, as
INP-Former and Dinomaly do. The ground-truth masks have to be resized to this region as well. With \emph{loose masks}, a mask is
resized bilinearly and every pixel with a nonzero value counts as defective, which widens each defect by a band of boundary pixels.
With \emph{strict masks}, it is resized by nearest-neighbor interpolation, so every pixel keeps its original label. The rule changes
only the pixel-level metrics.

Dinomaly's evaluation code uses loose masks~\cite{guo2025dinomaly}. INP-Former's current code thresholds the resized mask at 0.5,
which is close to the strict rule. We evaluated the released multi-class weights of both methods on MVTec AD and VisA with
INP-Former's metric code. With loose masks, INP-Former reproduces its published numbers~\cite{luo2025inpformer} within 0.05 points on
every metric except AUPRO, which differs by 0.22, and Dinomaly reproduces its published numbers~\cite{guo2025dinomaly} within 0.5
points on every metric except pixel AP on VisA, which is 1.36 lower. With the masks thresholded at 0.5 instead, pixel AP falls 3.0
(MVTec AD) and 4.5 (VisA) points below the published values for INP-Former, and 2.9 and 5.9 points for Dinomaly. Our strict masks give
drops of the same size. We therefore compare \method with the
published numbers under loose masks (\mTabPublished{}), and we compare it with our own runs of both methods under strict masks
(\cref{sec:supp_strict}).

\section{Per-category results}
\label{sec:supp_percat}

\Cref{tab:supp_percat_mvtec,tab:supp_percat_visa,tab:supp_percat_btad} give the results of \method for every category of MVTec
AD~\cite{bergmann2019mvtec}, VisA~\cite{zou2022visa} and BTAD~\cite{mishra2021vtadl}, with the protocol of \mTabPublished{}. The last
column gives the mAD with strict masks. The mean over the categories is the \method row of \mTabPublished{} (loose masks) and of
\cref{tab:supp_strict} (strict masks).

\begin{table*}[t]
\centering
\small
\setlength{\tabcolsep}{6pt}
\begin{tabular}{@{}lccccccccc@{}}
\toprule
& \multicolumn{3}{c}{Image level} & \multicolumn{4}{c}{Pixel level} & & \\
\cmidrule(lr){2-4}\cmidrule(lr){5-8}
Category & AUROC & AP & F1max & AUROC & AP & F1max & AUPRO & mAD & mAD, strict \\
\midrule
bottle & 100.00 & 100.00 & 100.00 & 99.07 & 86.33 & 83.22 & 96.35 & 95.00 & 94.62 \\
cable & 99.93 & 99.95 & 98.91 & 98.88 & 75.52 & 75.60 & 95.73 & 92.08 & 91.39 \\
capsule & 98.56 & 99.68 & 98.64 & 99.05 & 66.39 & 62.33 & 97.80 & 88.92 & 88.13 \\
carpet & 100.00 & 100.00 & 100.00 & 99.42 & 72.83 & 73.50 & 98.27 & 92.00 & 91.10 \\
grid & 100.00 & 100.00 & 100.00 & 99.50 & 63.21 & 61.16 & 98.05 & 88.85 & 87.42 \\
hazelnut & 100.00 & 100.00 & 100.00 & 99.59 & 86.57 & 80.36 & 97.51 & 94.86 & 94.11 \\
leather & 100.00 & 100.00 & 100.00 & 99.49 & 60.58 & 59.06 & 98.70 & 88.26 & 87.28 \\
metal nut & 100.00 & 100.00 & 100.00 & 98.05 & 82.79 & 88.27 & 95.58 & 94.96 & 94.58 \\
pill & 99.51 & 99.91 & 98.94 & 97.39 & 71.11 & 69.37 & 97.62 & 90.55 & 90.09 \\
screw & 98.89 & 99.64 & 96.52 & 99.64 & 69.41 & 65.05 & 98.32 & 89.64 & 88.86 \\
tile & 100.00 & 100.00 & 100.00 & 98.19 & 78.38 & 76.66 & 94.16 & 92.48 & 91.87 \\
toothbrush & 100.00 & 100.00 & 100.00 & 99.25 & 64.79 & 69.08 & 96.03 & 89.88 & 87.82 \\
transistor & 98.96 & 97.69 & 98.77 & 94.99 & 67.60 & 64.67 & 82.89 & 86.51 & 86.23 \\
wood & 99.65 & 99.89 & 99.17 & 98.10 & 76.52 & 69.87 & 96.64 & 91.41 & 90.76 \\
zipper & 100.00 & 100.00 & 100.00 & 99.43 & 78.90 & 77.10 & 98.21 & 93.38 & 92.98 \\
\midrule
Mean & 99.70 & 99.78 & 99.40 & 98.67 & 73.40 & 71.69 & 96.12 & 91.25 & 90.48 \\
\bottomrule
\end{tabular}
\caption{\textbf{Per-category results of \method on MVTec AD}~\cite{bergmann2019mvtec}, with the region and loose masks of \mTabPublished{}. Last column: mAD with strict masks. Mean: the mean over categories, \ie the \method row of \mTabPublished{}.}
\label{tab:supp_percat_mvtec}
\end{table*}

\begin{table*}[t]
\centering
\small
\setlength{\tabcolsep}{6pt}
\begin{tabular}{@{}lccccccccc@{}}
\toprule
& \multicolumn{3}{c}{Image level} & \multicolumn{4}{c}{Pixel level} & & \\
\cmidrule(lr){2-4}\cmidrule(lr){5-8}
Category & AUROC & AP & F1max & AUROC & AP & F1max & AUPRO & mAD & mAD, strict \\
\midrule
candle & 98.22 & 98.27 & 92.75 & 99.56 & 49.85 & 50.63 & 96.68 & 83.71 & 81.93 \\
capsules & 98.87 & 99.25 & 96.55 & 99.79 & 74.65 & 72.07 & 98.66 & 91.41 & 90.64 \\
cashew & 98.54 & 99.33 & 96.45 & 99.22 & 74.81 & 70.04 & 96.87 & 90.75 & 90.26 \\
chewinggum & 99.78 & 99.89 & 98.49 & 99.36 & 76.64 & 71.21 & 92.13 & 91.07 & 90.96 \\
fryum & 99.16 & 99.59 & 96.48 & 97.39 & 56.53 & 57.41 & 93.73 & 85.76 & 85.07 \\
macaroni1 & 98.99 & 98.81 & 96.15 & 99.78 & 41.82 & 46.22 & 97.80 & 82.80 & 80.22 \\
macaroni2 & 98.47 & 98.46 & 95.00 & 99.84 & 32.72 & 42.49 & 99.33 & 80.90 & 77.23 \\
pcb1 & 99.16 & 99.13 & 96.55 & 99.54 & 88.20 & 80.61 & 96.25 & 94.21 & 94.17 \\
pcb2 & 99.39 & 99.32 & 98.04 & 98.73 & 39.85 & 38.05 & 93.00 & 80.91 & 80.04 \\
pcb3 & 99.34 & 99.33 & 97.00 & 98.49 & 37.61 & 38.41 & 94.74 & 80.70 & 80.11 \\
pcb4 & 99.87 & 99.87 & 98.04 & 98.68 & 57.60 & 54.82 & 94.03 & 86.13 & 85.34 \\
pipe fryum & 99.62 & 99.82 & 98.00 & 99.39 & 71.00 & 68.75 & 96.67 & 90.46 & 89.82 \\
\midrule
Mean & 99.12 & 99.26 & 96.63 & 99.15 & 58.44 & 57.56 & 95.82 & 86.57 & 85.48 \\
\bottomrule
\end{tabular}
\caption{\textbf{Per-category results of \method on VisA}~\cite{zou2022visa}, with the region and loose masks of \mTabPublished{}. Last column: mAD with strict masks. Mean: the mean over categories, \ie the \method row of \mTabPublished{}.}
\label{tab:supp_percat_visa}
\end{table*}

\begin{table*}[t]
\centering
\small
\setlength{\tabcolsep}{6pt}
\begin{tabular}{@{}lccccccccc@{}}
\toprule
& \multicolumn{3}{c}{Image level} & \multicolumn{4}{c}{Pixel level} & & \\
\cmidrule(lr){2-4}\cmidrule(lr){5-8}
Category & AUROC & AP & F1max & AUROC & AP & F1max & AUPRO & mAD & mAD, strict \\
\midrule
product 01 & 99.51 & 99.79 & 98.00 & 98.12 & 69.57 & 65.92 & 82.89 & 87.69 & 86.77 \\
product 02 & 92.68 & 98.87 & 95.59 & 97.22 & 77.35 & 69.85 & 63.86 & 85.06 & 84.94 \\
product 03 & 99.87 & 98.49 & 97.62 & 99.89 & 81.83 & 74.36 & 99.46 & 93.07 & 92.81 \\
\midrule
Mean & 97.36 & 99.05 & 97.07 & 98.41 & 76.25 & 70.04 & 82.07 & 88.61 & 88.17 \\
\bottomrule
\end{tabular}
\caption{\textbf{Per-category results of \method on BTAD}~\cite{mishra2021vtadl}, with the region and loose masks of \mTabPublished{}. Last column: mAD with strict masks. Mean: the mean over categories, \ie the \method row of \mTabPublished{}.}
\label{tab:supp_percat_btad}
\end{table*}

\section{Results with strict masks}
\label{sec:supp_strict}

\Cref{tab:supp_strict} gives the comparison of \mSecStrict{}. Here we run Dinomaly~\cite{guo2025dinomaly} and
INP-Former~\cite{luo2025inpformer} ourselves and evaluate all three methods with the same metric code and strict masks. Their anomaly
maps and image scores come from the authors' code. The comparison is tested with a paired bootstrap~\cite{efron1993bootstrap}. Each
of 300 replicates resamples, within every category, the normal and the anomalous test images separately with replacement, so that
every category keeps its size and both classes, and all three methods are evaluated on the same resample. \method has the higher mAD
in all 300 replicates against both baselines on every dataset. Its lead over Dinomaly is 1.12, 1.58 and 1.40 mAD on MVTec AD, VisA
and BTAD, with 95\% intervals $[0.97, 1.27]$, $[1.42, 1.88]$ and $[0.83, 2.08]$, and its lead over INP-Former is 0.82, 1.72 and
2.29, with intervals $[0.63, 0.99]$, $[1.45, 2.07]$ and $[1.73, 2.92]$. The leads are the differences of the values in
\cref{tab:supp_strict}, as in the main text.

    \begin{table*}[t]
    \centering
    \small
    \setlength{\tabcolsep}{6pt}
    \begin{tabular}{@{}llcccccccc@{}}
    \toprule
    & & \multicolumn{3}{c}{Image level} & \multicolumn{4}{c}{Pixel level} & \\
    \cmidrule(lr){3-5}\cmidrule(lr){6-9}
    Dataset & Method & AUROC & AP & F1max & AUROC & AP & F1max & AUPRO & mAD \\
    \midrule
    \multirow{3}{*}{MVTec AD~\cite{bergmann2019mvtec}}
    & Dinomaly~\cite{guo2025dinomaly}      & 99.69 & 99.83 & 99.27 & 98.33 & 66.28 & 67.27 & 94.89 & 89.36 \\
    & INP-Former~\cite{luo2025inpformer}   & 99.67 & \textbf{99.88} & 99.20 & 98.44 & 67.80 & 67.66 & 94.95 & 89.66 \\
    & \textbf{\method (ours)}              & \textbf{99.70} & 99.78 & \textbf{99.40} & \textbf{98.63} & \textbf{70.16} & \textbf{69.81} & \textbf{95.89} & \textbf{90.48} \\
    \midrule
    \multirow{3}{*}{VisA~\cite{zou2022visa}}
    & Dinomaly~\cite{guo2025dinomaly}      & 98.85 & 99.00 & 96.51 & 98.75 & 47.17 & 51.70 & 95.33 & 83.90 \\
    & INP-Former~\cite{luo2025inpformer}   & 98.90 & 99.02 & 96.57 & 98.96 & 46.62 & 51.08 & 95.19 & 83.76 \\
    & \textbf{\method (ours)}              & \textbf{99.12} & \textbf{99.26} & \textbf{96.63} & \textbf{99.18} & \textbf{53.98} & \textbf{54.22} & \textbf{96.00} & \textbf{85.48} \\
    \midrule
    \multirow{3}{*}{BTAD~\cite{mishra2021vtadl}}
    & Dinomaly~\cite{guo2025dinomaly}      & 95.58 & 98.43 & 95.92 & 98.10 & 72.07 & 68.60 & 78.68 & 86.77 \\
    & INP-Former~\cite{luo2025inpformer}   & 95.45 & 98.47 & 95.90 & 97.83 & 70.01 & 66.78 & 76.70 & 85.88 \\
    & \textbf{\method (ours)}              & \textbf{97.36} & \textbf{99.05} & \textbf{97.07} & \textbf{98.48} & \textbf{74.66} & \textbf{68.97} & \textbf{81.65} & \textbf{88.17} \\
    \bottomrule
    \end{tabular}
    \caption{\textbf{Multi-class results with strict masks.} All methods are run and evaluated by us with the same metric code, on the
    full test sets and the region of \mTabPublished{}, with \emph{strict masks}: the ground-truth masks are resized by
    nearest-neighbor interpolation, so every pixel keeps its original label. Dinomaly and INP-Former: the authors' code and released
    weights on MVTec AD and VisA, and the authors' code and default settings, trained by us, on BTAD. Best in bold.}
    \label{tab:supp_strict}
    \end{table*}

\section{Full-image results}
\label{sec:supp_full}

\mTabPublished{} and \cref{tab:supp_strict} evaluate all methods on the central region that INP-Former and Dinomaly evaluate.
\method produces a map of the whole image, and \cref{tab:supp_full} gives its results on the full image, resized to $256\times256$,
with strict masks. These are the numbers behind the full-image comparison in \mSecStrict{}.

\begin{table*}[t]
\centering
\small
\setlength{\tabcolsep}{6pt}
\begin{tabular}{@{}lcccccccc@{}}
\toprule
& \multicolumn{3}{c}{Image level} & \multicolumn{4}{c}{Pixel level} & \\
\cmidrule(lr){2-4}\cmidrule(lr){5-8}
Dataset & AUROC & AP & F1max & AUROC & AP & F1max & AUPRO & mAD \\
\midrule
MVTec AD & 99.63 & 99.75 & 98.98 & 98.81 & 69.03 & 69.16 & 96.59 & 90.28 \\
VisA     & 98.68 & 98.74 & 96.23 & 99.34 & 53.99 & 54.10 & 96.58 & 85.38 \\
BTAD     & 97.50 & 98.93 & 96.59 & 98.47 & 73.99 & 68.31 & 81.20 & 87.85 \\
\bottomrule
\end{tabular}
\caption{\textbf{\method on the full image} with strict masks.}
\label{tab:supp_full}
\end{table*}

\end{document}